\documentclass[pdflatex,sn-mathphys]{sn-jnl}
\jyear{2021}
\theoremstyle{thmstyleone}

\usepackage{booktabs} 
\usepackage{arydshln} 
\theoremstyle{thmstyletwo}

\theoremstyle{thmstylethree}

\usepackage{amsmath,amssymb} 
\usepackage{cleveref}
\usepackage{color}
\usepackage{multirow}
\usepackage{graphicx}
\usepackage{comment}
\usepackage{changepage}
\usepackage{wrapfig}
\usepackage{colortbl} 
\usepackage{arydshln} 
\usepackage{amsthm}
\usepackage{bm}
\usepackage{rotating}

\definecolor{darkgreen}{RGB}{5,102,8}
\newcommand{\benchname}{LongToM}
\newcommand{\methodname}{CoMind}

\begin{document}

\title[CoMind for Long-term ToM]
{A world-modelling account of long-term theory of mind in humans and machines}

\author[1,2]{Zhengqi Wang}\email{zhengqiw6@gmail.com}
\equalcont{These authors contributed equally to this work.}
\author[3]{Hao Liu}\email{liuh36@uci.edu}
\equalcont{These authors contributed equally to this work.}
\author[1,2]{Shanshan You}\email{yss26@mails.tsinghua.edu.cn}
\author[1]{Jinghang Ai}\email{ajh25@mails.tsinghua.edu.cn}
\author[1]{Jiaxuan Zhao}\email{zhaojx25@mails.tsinghua.edu.cn}
\author[1]{Yixi Chen}\email{cyx25@mails.tsinghua.edu.cn}
\author[1]{Tianyi Cheng}\email{chengty24@mails.tsinghua.edu.cn }
\author[1]{Yujia Zhou}\email{zhouyujia@mail.tsinghua.edu.cn}
\author*[1,2]{Liyuan Wang}\email{liyuanwang@tsinghua.edu.cn}
\affil[1]{Department of Psychological and Cognitive Sciences, Tsinghua University, Beijing, China}
\affil[2]{IDG/McGovern Institute for Brain Research, Tsinghua University, Beijing, China}
\affil[3]{Department of Cognitive Sciences, University of California, Irvine}

\abstract{
Social coordination depends on tracking what others learn about the world and about one another. How accumulated social experience supports accurate and efficient judgements about other minds remains unclear. Here we investigate long-term theory of mind in people and language models across evolving social interactions. Even at a fixed order of attribution, language models are less accurate when they must combine more perspectives, and competing information further disrupts their judgements. By formulating world modelling and mental-state inference as sequential state estimation, we derive a cognitively inspired mental world model that continually updates a structured memory of others' perspectives. Reusing this memory improves accuracy and token efficiency across representative open and proprietary language models, with accuracy gains extending to multi-party conversations, human-authored dialogue and multi-agent gameplay. With the same base model, accuracy rises from 69.4\% to 98.6\% while token use per question falls by 72\%. In a human pilot, participants who spontaneously record each update and its audience, mirroring the model's memory structure, outperform their peers on higher-order questions. Given a completed record, participants who filter evidence one perspective at a time, following the model's procedure, likewise outperform their peers. These findings provide a computational basis for understanding and building social intelligence, linking what individuals learn about other minds to what they can achieve collectively.\footnote{The project webpage: \url{https://tom-cl.cn/longterm-tom/}}
}


\maketitle

\section{Introduction}\label{sec1}

\begin{figure}[!tp]\centering
\includegraphics[width=\textwidth,height=0.85\textheight,keepaspectratio]{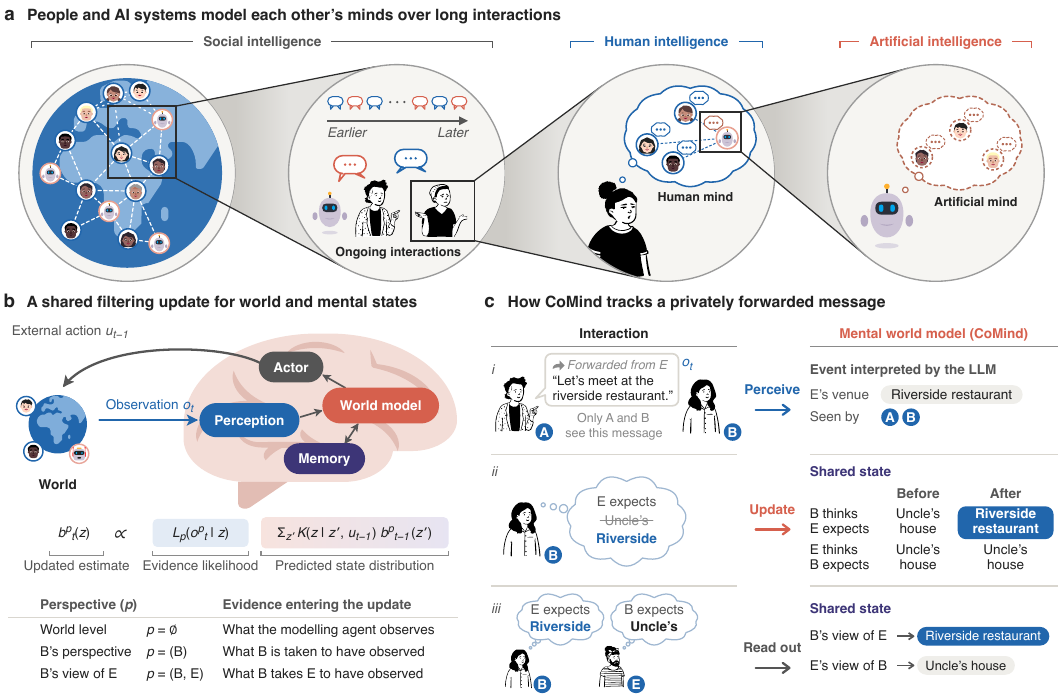}
\caption{\textbf{Mental world modelling in extended social interactions.}
\textbf{a}, People and AI systems continually revise their understanding of what others know about the world and about one another. Blue and orange speech bubbles indicate conversations between people and those involving AI, respectively.
\textbf{b}, World modelling and belief attribution share a filtering update. The state estimate $b_t^p(z)$ combines a prediction from the transition model $K$ with the likelihood $L_p$ of the new evidence $o_t^p$. The perspective $p$ determines which evidence enters the update, from the modelling agent's own observations ($p=\varnothing$) to what one person takes another to have observed, as in B's view of E ($p=(\mathrm{B},\mathrm{E})$)~\cite{gmytrasiewicz2005,baker2017}. The agent architecture is adapted from ref.~\cite{lecun2022path}.
\textbf{c}, A private forward in \benchname{} illustrates how \methodname{} tracks higher-order beliefs. (i) A language model interprets E's message forwarded by A to B, identifying the proposed venue and who sees the forward. (ii) \methodname{} updates B's view of E while preserving E's view of B. (iii) Reading the shared state in the two perspective orders yields different answers to the corresponding second-order questions.
}
\label{fig1}
\end{figure}

Intelligent behaviour depends on using experience to guide action in a changing world. For humans, much of this adaptation takes place through social coordination, which brings together knowledge and effort to address problems beyond the reach of individuals~\cite{tomasello2005sharing}. Working together requires understanding how others interpret a situation and anticipating how they will respond~\cite{clark1981,schilbach2013secondperson,hawkins2020reference}. These judgements draw on theory of mind (ToM), the capacity to attribute mental states to others~\cite{premack1978} and a core component of social intelligence~\cite{woolley2010,engel2014}. As interactions unfold, what one person knows and what others take that person to know can change at different times. We frame this evolving understanding of other minds across successive encounters as \emph{long-term ToM}, through which accumulated social experience guides collective action. As language models increasingly interact with people and other agents~\cite{gabriel2024ethics}, a shared question for cognitive science and artificial intelligence (AI) is how human and intelligent agents learn about their partners over time to sustain social coordination (Fig.~\ref{fig1}a).

Research on ToM in language models has primarily assessed the accuracy of individual judgements in stories and dialogues~\cite{strachan2024,street2024,kim2023fantom,xu2024opentom,xiao2025dynamic}. Within a single interaction, the required depth of attribution can shift from what a partner believes (first order) to what that partner thinks another person believes (second order) and beyond~\cite{wimmer1983,perner1985}. The difficulty of higher-order judgements depends on how information spreads through a group. A single event witnessed by the whole group can support several levels of attribution, whereas a private exchange can make the answer depend on whose perspective is taken first~\cite{clark1981,you2026beyond}. Tracking beliefs over longer histories poses a problem of continual learning, as earlier evidence may still explain one person's beliefs after others have revised theirs~\cite{wang2023adaptability,wang2024comprehensive}. Language models that assist people, interpret social events or simulate human groups must account for the evolving perspectives of many individuals across repeated encounters~\cite{park2023generative,brinkmann2023machine}. Sustaining accurate social inference therefore also requires efficient use of time, memory and computation.

Human cognition routinely supports social reasoning under constraints on time and working memory~\cite{griffiths2015resources}. People use information about who witnessed an event to judge what others know~\cite{clark1981}, and cognitive accounts propose efficient but limited belief tracking alongside more flexible, resource-demanding reasoning~\cite{apperly2009}. Computational models describe ToM as inference about a person's internal mental states from what that person observes and how they act~\cite{baker2009,baker2017}. We connect mental-state inference to world modelling in AI through a shared mathematical formulation of sequential state estimation (Fig.~\ref{fig1}b). A world model predicts the state of the external environment from its previous estimate and revises that prediction using the agent's observations~\cite{kaelbling1998,ha2018}. To estimate another person's belief about the same environment, a mental world model applies the same update using the evidence available to that person. At higher orders, the relevant evidence depends on what one person takes another to have observed, which may become known only later~\cite{gmytrasiewicz2005,hu2023jp}. For example, E may learn of a change of venue through a private message, yet B may still expect E at the original venue until learning days later that E received the message.

To track evolving mental states efficiently across individuals and encounters, we derive \textbf{Co}ntinual \textbf{Mind} (\textbf{\methodname{}}), a cognitively inspired mental world model that equips pretrained language models with a structured memory of other minds without retraining (Fig.~\ref{fig1}c). The language model interprets each incoming message, and \methodname{} revises the affected perspectives in a shared state, retaining earlier information wherever it remains relevant. Subsequent judgements follow the required sequence of perspectives through the shared state, distributing the cost of interpreting each event across questions. To examine how interaction length and attribution depth shape the accuracy and efficiency of long-term ToM, we introduce \benchname{}, a unified benchmark for people and language models. As a group repeatedly revises a shared plan, explicit rules for information access and belief revision allow us to trace how individual and higher-order beliefs evolve. We vary the intervening history while preserving belief-relevant events and probe attributions up to fifth order. On matched questions, participants' written notes~\cite{zhang1994representations} allow us to compare how people and machines organise evidence across perspectives.

On \benchname{}, longer histories increase the cost of direct answering, while accuracy declines when more perspectives must be combined or competing information intervenes. \methodname{} substantially improves accuracy and token efficiency across representative open and proprietary language models. With the same base model, accuracy rises from 69.4\% to 98.6\% while token use per question falls by 72\%, including the cost of maintaining the shared state. Accuracy gains extend to multi-party conversations, human-authored dialogue and multi-agent gameplay. Causal interventions reveal person-specific evidence retrieval in language models and show how \methodname{} derives distinct judgements from the same evidence by combining perspectives in different orders. In a human pilot, participants' written notes reveal behavioural counterparts to core operations of \methodname{}. Many participants spontaneously construct records closely resembling the model's structured memory, while others reproduce its ordered perspective filtering after instruction. Both strategies are associated with substantially greater accuracy on higher-order judgements. Our findings point to a shared computational basis for social intelligence in humans and machines, linking what individuals learn about other minds to what they can achieve collectively.

\section{Results}\label{sec2}

Long-term ToM requires an agent to revise its understanding of other minds as events unfold while retaining earlier information that remains relevant to different people (Fig.~\ref{fig1}a). We formulate world modelling and mental-state inference as two instances of sequential state estimation from partial observations (Fig.~\ref{fig1}b, Methods). For a latent state $z_t$ and perspective $p$, let $b_t^p(z)$ denote the probability assigned to $z_t=z$ given the evidence available from that perspective through step $t$. With new evidence $o_t^p$, the estimate follows the Bayesian filtering update
\[
    b_t^p(z)
    \propto
    L_p(o_t^p \mid z)
    \sum_{z'} K(z \mid z',u_{t-1})\,b_{t-1}^p(z').
\]
The transition model $K$ predicts the current state distribution from the previous estimate, accounting for a known external action $u_{t-1}$ where applicable. The likelihood $L_p$ weights this prediction according to how well each possible state explains the new evidence. The perspective $p$ determines which observations enter the update. At the world level ($p=\varnothing$), the modelling agent uses its own observations. Estimating B's belief ($p=(\mathrm{B})$) draws on what the agent takes B to have observed, while estimating B's view of E ($p=(\mathrm{B},\mathrm{E})$) draws on what B takes E to have observed.

To reuse this evidence across individuals and orders of attribution, \methodname{} maintains a structured memory of other minds in a shared state $s_t$ (Fig.~\ref{fig1}c, Methods). Given the state $s_t$ immediately before observation $o_t$, a language model interprets the observation, and an update rule combines this interpretation with the current state to select an internal action $a_t$ specifying which perspectives to revise and how. Applying $a_t$ yields the updated state $s_{t+1}$, from which the estimates $b_t^p$ are read by following the corresponding perspective chains. We instantiate this framework through belief tracking in conversations, compiling rules for information access and belief revision into an update program (Methods). For example, when A privately forwards E's message to B, B learns of E's revised plan, while E remains unaware of the forward. Reading the same updated state along $(\mathrm{B},\mathrm{E})$ yields the riverside restaurant, whereas reading it along $(\mathrm{E},\mathrm{B})$ yields the original venue, Uncle's house. We introduce \benchname{} to evaluate how maintaining and reusing this state supports accurate and efficient long-term ToM as interaction histories grow longer and judgements require more perspectives.

\begin{figure}[!tp]\centering
\includegraphics[width=\textwidth,height=0.85\textheight,keepaspectratio]{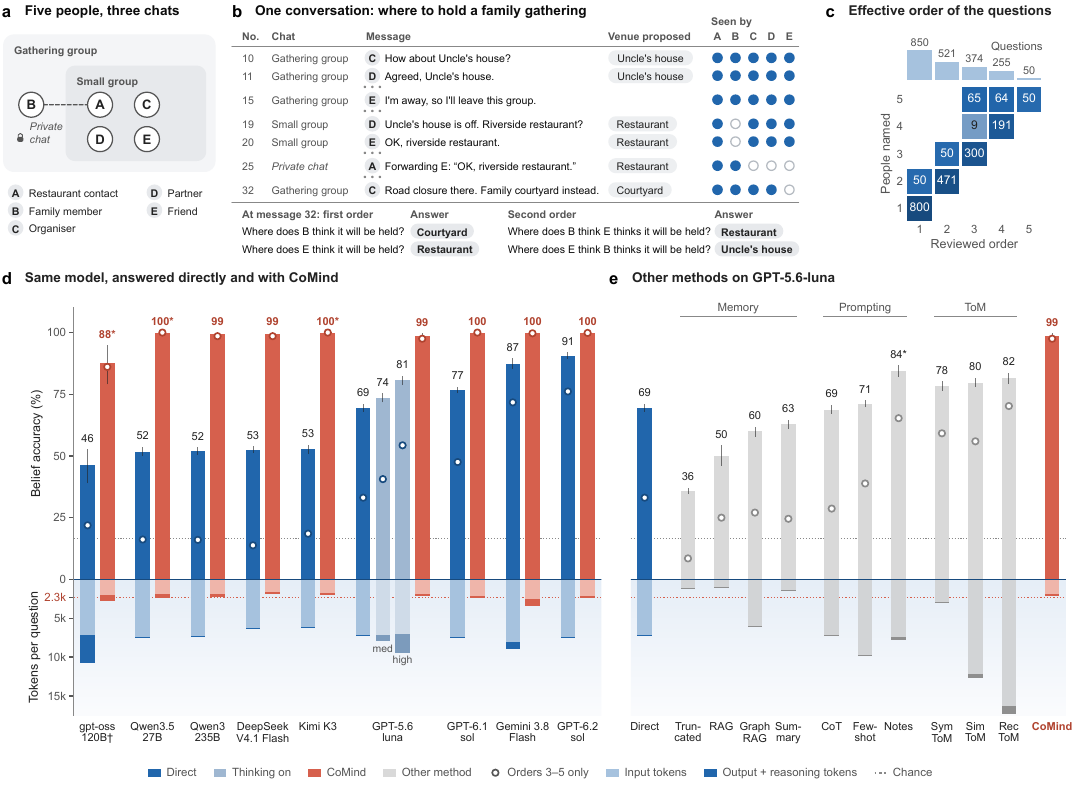}
\caption{\textbf{Mental world modelling improves accuracy and efficiency across language models.}
\textbf{a}, Chat membership in an example conversation from \benchname{}. Each coloured outline encloses the participants in one chat.
\textbf{b}, Selected messages about the venue for a family gathering, with filled dots indicating who sees each message. The private forward in message 25 leads to different answers when the order of attribution is reversed.
\textbf{c}, Distribution of 2,050 belief questions by the number of people named (rows) and the belief order assigned during human review (columns). Bars show the total number of questions at each reviewed order.
\textbf{d}, Belief accuracy (top) and tokens per question (bottom) across representative language models answering directly, with additional reasoning where tested, or with \methodname{}.
\textbf{e}, Comparison of memory methods, prompting strategies and ToM methods using GPT-5.6-luna. In \textbf{d} and \textbf{e}, the full evaluation comprises 50 conversations of approximately 500 messages each. Open circles indicate accuracy on third- to fifth-order questions. Shared processing costs are amortised across questions about the same conversation. The dotted red line marks the median token use with \methodname{} across the nine models. Asterisks mark subset evaluations. Error bars show 95\% confidence intervals from 2,000 bootstrap resamples of conversations.
}
\label{fig2}
\end{figure}

\begin{figure}[!tp]\centering
\includegraphics[width=\textwidth,height=0.85\textheight,keepaspectratio]{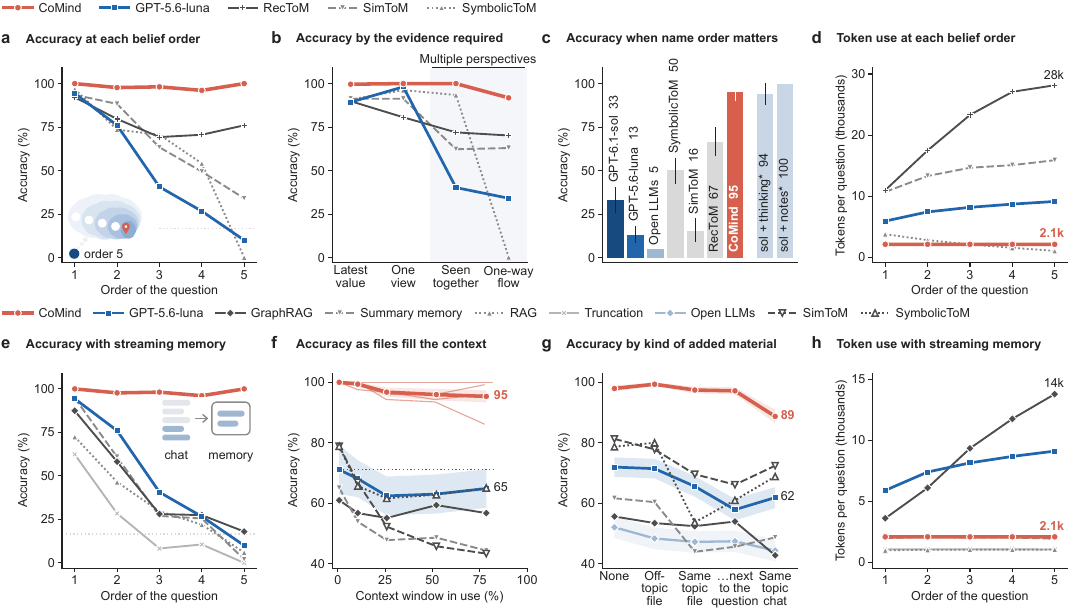}
\caption{\textbf{Mental world modelling supports higher-order ToM and reduces interference in long contexts.}
Unless otherwise indicated, comparisons use GPT-5.6-luna.
\textbf{a,d}, Accuracy (\textbf{a}) and tokens per question (\textbf{d}) by belief order for direct answering, three ToM baselines and \methodname{}.
\textbf{b}, Performance by the evidence required. Questions requiring multiple perspectives are subdivided according to whether the most recent value jointly witnessed by all named participants supplies the answer (seen together) or fails to do so (one-way flow).
\textbf{c}, Comparison on 129 questions for which reordering the same participants changes the correct answer. 
Asterisks indicate evaluations on 10--20 cases.
\textbf{e,h}, Corresponding comparisons of accuracy and token use by belief order for four streaming memory methods, full-context answering and \methodname{} at approximately 500 messages.
\textbf{f,g}, Effects of context-window occupancy (\textbf{f}, 123 questions from three conversations) and the topic, position and format of added material (\textbf{g}, 779 questions from 20 conversations). All methods within each panel use the same conversations, with reference answers unchanged. In \textbf{f}, markers show means across four combinations of file topic and position. Thin red lines show individual conditions for \methodname{}, and the dotted blue line marks direct answering without added files.
In \textbf{d} and \textbf{h}, shared processing costs are amortised across questions within each conversation. Dotted grey lines indicate chance. Error bars and shaded bands show 95\% confidence intervals across conversations.
}
\label{fig3}
\end{figure}

\subsection{Mental world modelling improves the accuracy and efficiency of long-term ToM}
\label{sec:bench}

In \benchname{}, participants repeatedly revise a shared plan across group and private chats. Changes in chat membership and private forwards give each participant a different history of observations (Fig.~\ref{fig2}a,b). In the example introduced in Fig.~\ref{fig1}c, a subsequent change of venue reaches B but not E. B now expects to meet in the family courtyard, while E still expects the riverside restaurant and believes that B expects to meet at Uncle's house. We evaluate 50 human-reviewed conversations involving five participants, each with five versions ranging from approximately 100 to 500 messages. Longer versions add everyday exchanges while preserving the belief-relevant events, their audiences and the reference answers. At each length, the same 2,050 belief questions probe successive points in the interaction at depths up to fifth order. We distinguish the number of people named in a question from its reviewed order, which counts the levels of attribution at which the answer or its determining event changes (Methods). Of the 179 questions naming five people, 50 qualify as fifth order, with a different message determining the attributed belief at each successive level (Fig.~\ref{fig2}c and Supplementary Fig.~\ref{sf1}).

\paragraph{Benchmark performance across models and methods}

A single exchange can inform many subsequent judgements about different people. We therefore assess belief accuracy alongside mean token use per question, amortising shared processing costs across questions about the same conversation. At approximately 500 messages, direct-answering accuracy ranges from 46\% to 91\% across a variety of representative open and proprietary language models. All of them are less accurate on third- to fifth-order questions than on the full set (Fig.~\ref{fig2}d). Additional reasoning improves accuracy at a higher token cost. For GPT-5.6-luna, medium-effort reasoning raises accuracy from 69.4\% to 73.6\% with an average of 796 additional reasoning tokens per question (Supplementary Fig.~\ref{sf2}f). Adding \methodname{} improves accuracy and reduces token use across all language models, including those evaluated on subsets of cases. Eight reach approximately 99\% accuracy or higher, including DeepSeek-V4.1-Flash and GPT-6.2-sol, which score 53\% and 91\%, respectively. The remaining model, gpt-oss-120B, improves from 46\% to 88\% (Fig.~\ref{fig2}d).

Using GPT-5.6-luna as a common base model, we examine how different ways of retaining and using social information affect accuracy and efficiency (Fig.~\ref{fig2}e and Supplementary Table~2). Memory-based methods select, compress or organise conversation content, leaving the answering model to infer what each participant has learned and what they take others to know. Truncation to the last 20 messages, retrieval-augmented generation (RAG)~\cite{lewis2020rag} and a running summary~\cite{wang2025recursively} each use fewer tokens per question than \methodname{}, but achieve accuracies of 36\%, 50\% and 63\%, respectively. Graph-based retrieval (GraphRAG)~\cite{edge2024graphrag} reaches 60\% at approximately 6,000 tokens per question. Chain-of-thought~\cite{wei2022cot} and few-shot prompting~\cite{brown2020gpt3} use approximately 7,000--10,000 tokens per question and achieve accuracies of 69\% and 71\%, close to direct answering. A structured note-taking prompt that guides the model to record who sees each message and filter the evidence in the order of attribution reaches 84\% accuracy on a subset of cases (Notes in Fig.~\ref{fig2}e).

Methods designed specifically for ToM differ in how they construct and combine perspectives. SymbolicToM~\cite{sclar2023symbolictom} bases higher-order updates on jointly witnessed events and achieves 78\% accuracy. SimToM~\cite{wilf2024simtom} filters the conversation from an individual's perspective and leaves further perspective reasoning to the language model, reaching 80\%. RecToM~\cite{lei2026rectom} constructs successive perspectives for each question, achieving the highest accuracy among the three at 82\% and using approximately 17,000 tokens per question. By updating the affected perspectives as events unfold, \methodname{} allows subsequent judgements to reuse the same structured memory. On the full set of 2,050 belief questions, it achieves 98.6\% accuracy (95\% CI, 97--100\%) at approximately 2,100 tokens per question, including state construction and updates. This amounts to about one-eighth of RecToM's token use. The accuracy advantage widens on the 679 third- to fifth-order questions, with GPT-5.6-luna answering 33\% correctly on its own, 70\% with RecToM and over 97\% with \methodname{} (Fig.~\ref{fig2}e).

\paragraph{Effects of attribution depth and interaction length}

Questions of the same belief order can differ in how many perspectives must be combined to recover the answer and its determining event. A perspective can leave both unchanged while restricting the evidence available at the next level of attribution, so the number of required perspectives can exceed the reviewed belief order (Methods). We examine the 982 questions whose reference answers differ from the latest value in the conversation. Across five language models, each additional required perspective is associated with lower odds of a correct answer after accounting for belief order (Supplementary Fig.~\ref{sf2}a--e). Among third-order questions in this analysis, GPT-5.6-luna achieves 100\% accuracy when one perspective suffices, 51\% when two are required and 21\% when three are required. It answers none of the 13 questions requiring four perspectives correctly. On questions requiring multiple perspectives, SymbolicToM achieves 93\% accuracy when the most recent jointly witnessed value supplies the answer. Otherwise, accuracy falls below 1\% for SymbolicToM but remains at 92\% for \methodname{} (Fig.~\ref{fig3}b).

When information reaches participants unevenly, the order in which their perspectives are combined can determine the answer. On 129 questions whose answers change when the same participants are named in a different order, GPT-5.6-luna achieves 13\% accuracy when answering directly, 67\% with RecToM and 95\% with \methodname{} (Fig.~\ref{fig3}c). The computational cost of following the specified order depends on when the perspectives are constructed. RecToM reconstructs the perspective chain for each question through successive language-model calls, increasing token use from approximately 11,000 per first-order question to 28,000 per fifth-order question. By updating the affected perspectives as events unfold, \methodname{} allows subsequent judgements to follow different chains through the same shared state. Amortised token use consequently remains near 2,100 per question from first to fifth order. At fifth order, GPT-5.6-luna achieves 10\% accuracy when answering directly and 76\% with RecToM. With \methodname{}, it answers all 50 questions correctly using approximately one-thirteenth as many tokens as RecToM (Fig.~\ref{fig3}a,d).

To isolate the effect of interaction length, we add unrelated exchanges while holding the belief-relevant events and questions fixed. Extending conversations from approximately 100 to 500 messages more than triples the mean input for direct answering, from 2,300 to 7,500 tokens per question. Across the five lengths, overall accuracy varies little, ranging from 68\% to 70\% for GPT-5.6-luna answering directly and from 98.6\% to 99.9\% with \methodname{} (Supplementary Fig.~\ref{sf3}a,c). Memory-based methods reduce the amount of history supplied at question time, but each of them answers fewer than one in three questions correctly when multiple perspectives must be combined (Supplementary Fig.~\ref{sf3}b). At approximately 500 messages, RAG and a running summary each use fewer tokens per question than \methodname{}, yet answer only 6\% and 2\% of fifth-order questions correctly, respectively. GraphRAG reaches 18\% accuracy at fifth order while using approximately 14,000 tokens per question (Fig.~\ref{fig3}e,h).

Intervening information can also disrupt belief tracking when it offers a plausible alternative answer. We vary the amount, content and placement of additional material while preserving the reference answers and their determining events. When the conversation and added files occupy approximately 80\% of the context window, GPT-5.6-luna achieves a mean accuracy of 95\% with \methodname{}, compared with 65\% for direct answering, 57\% for GraphRAG and 44\% for a running summary (Fig.~\ref{fig3}f). In a separate experiment, adding an unrelated file has little effect on direct-answering accuracy (72\% to 71\%). A file describing another plan with the same candidate values reduces accuracy to 66\%, or to 58\% when placed immediately before the question. With \methodname{}, accuracy remains near 97\% in both same-topic file conditions. For language models, competing information causes greater interference with direct answering when presented after the determining evidence than before it (Supplementary Fig.~\ref{sf3}f). When competing information appears within the chat itself, \methodname{} achieves 89\% accuracy, compared with 62\% for direct answering and 72\% for SimToM, the strongest baseline in this condition (Fig.~\ref{fig3}g).

\begin{figure}[!tp]\centering
\includegraphics[width=\textwidth,height=0.85\textheight,keepaspectratio]{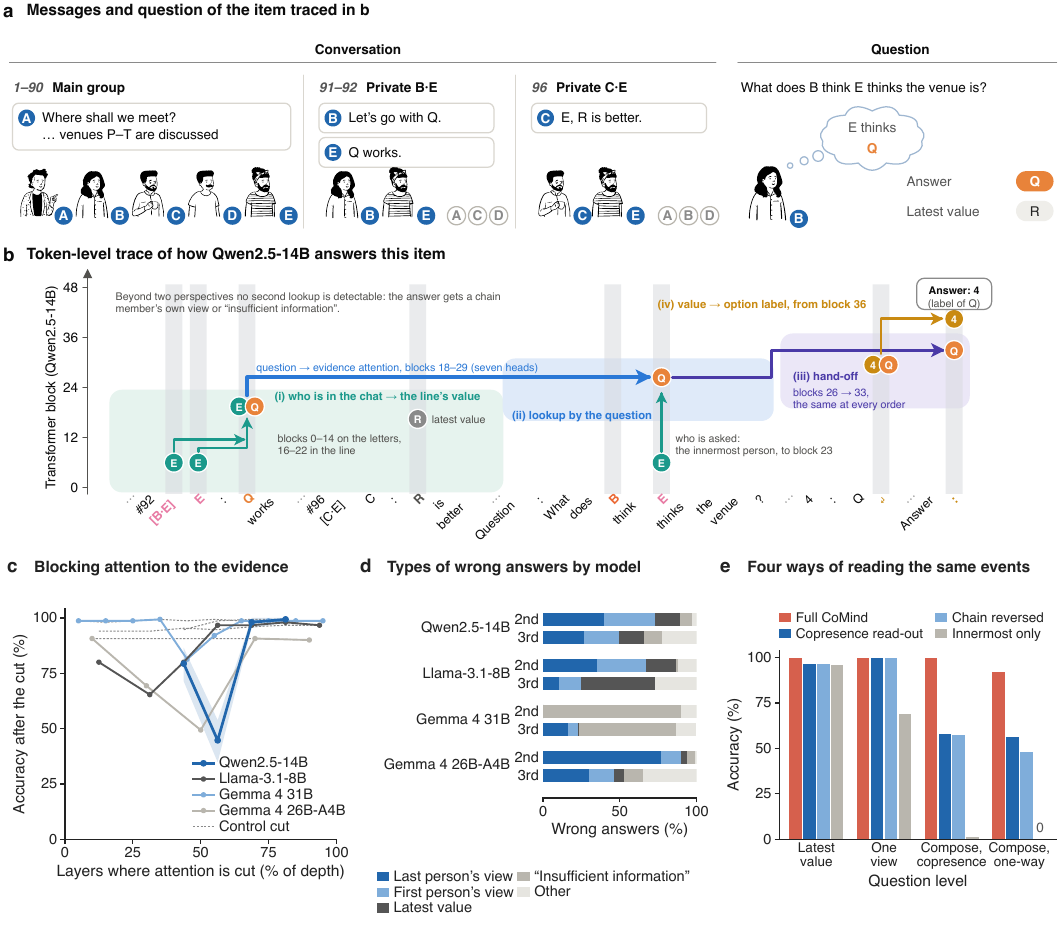}
\caption{\textbf{From person-specific retrieval to ordered perspective composition.}
\textbf{a}, B and E privately agree on venue Q before C suggests R to E in an exchange that B cannot see. The question asks where B thinks E expects to meet.
\textbf{b}, Token-level trace of Qwen2.5-14B answering the question in \textbf{a}. Chat membership is encoded at the venue token (i), E's name cues retrieval of Q (ii), and the retrieved value reaches the answer position (iii), where it is mapped to an option label (iv).
\textbf{c}, Accuracy in open language models after blocking attention from the question to evidence messages at successive layer depths. Dotted lines show the corresponding interventions on control messages. Shading indicates 95\% confidence intervals across cases.
\textbf{d}, Distribution of incorrect second- and third-order answers according to whether they match an individual belief, the latest value or another response category.
\textbf{e}, Accuracy for four readouts of the same events interpreted by \methodname{}, using the specified perspective order, the reversed order, the copresence readout or the innermost person's view alone. Question categories follow Fig.~\ref{fig3}b.
Panels \textbf{a--d} use the original 100 cases of \benchname{} at 100 messages. Panel \textbf{e} uses conversations of approximately 500 messages.
}
\label{fig4}
\end{figure}

\subsection{How people and language models reason across perspectives}
\label{sec:mech}

\begin{figure}[!tp]\centering
\includegraphics[width=\textwidth,height=0.85\textheight,keepaspectratio]{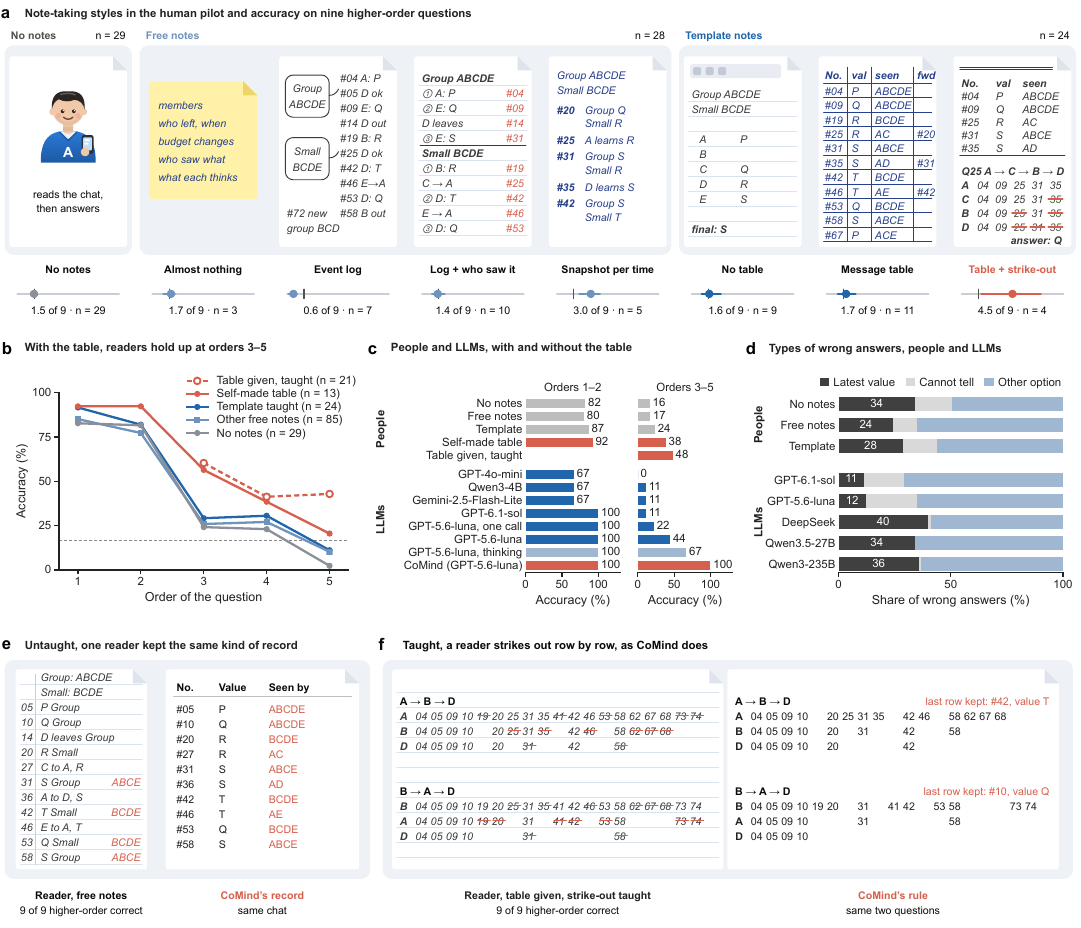}
\caption{\textbf{Structured memory and ordered perspective filtering in human reasoning.}
All participants read the same 100-message conversation from \benchname{}. Comparisons across separately recruited, non-randomised groups are descriptive.
\textbf{a}, Eighty-one adults work without notes, take notes freely or use a template derived from \methodname{}. Redrawn examples illustrate seven note-taking strategies. Dots and horizontal lines show mean scores on nine higher-order questions and 95\% confidence intervals across participants.
\textbf{b}, Accuracy by belief order. Of 98 additional free-note participants, 13 spontaneously construct a table recording each update and its audience. A further 21 receive the completed table and training in ordered filtering, answering only higher-order questions. Vertical ticks in \textbf{a} and the dotted line in \textbf{b} indicate chance.
\textbf{c}, Human and model accuracy on six first- and second-order questions and nine third- to fifth-order questions. One call denotes presenting all 60 benchmark questions with the full conversation in a single request.
\textbf{d}, Error distributions for humans on higher-order questions and for models answering directly on all belief questions.
\textbf{e,f}, Written records of two participants who answer all nine higher-order questions correctly (left) alongside the corresponding computations of \methodname{} (right). One spontaneously records the same sequence of updates, values and audiences as the model (\textbf{e}, redrawn). The other, taught to filter the table, retains the same messages as the model at every step of two third-order judgements that reverse the first two perspectives (\textbf{f}, transcribed). Red lines mark discarded entries.
}
\label{fig5}
\end{figure}

In \benchname{}, the order of attribution can determine which event supports the correct answer, even when the conversation and the people involved remain the same (Fig.~\ref{fig3}c). We ask how a single record of social experience can support distinct judgements about other minds. We first trace person-specific evidence retrieval in language models and test how \methodname{} combines perspectives through a shared memory (Fig.~\ref{fig4}). Participants' written notes then allow us to examine whether people spontaneously construct records resembling the model's structured memory and whether, after instruction, they retain the same evidence as the model at each step of a higher-order judgement (Fig.~\ref{fig5}).

\paragraph{From retrieval to ordered perspective composition}

Building on earlier work on evidence retrieval in belief tracking~\cite{prakash2025lookback}, we trace how language models answer higher-order questions on the original 100-case release of \benchname{} using 100-message conversations. In the example in Fig.~\ref{fig4}a, B and E privately agree on venue Q before C suggests venue R to E in an exchange that B cannot see. Asked where B thinks E expects to meet, Qwen2.5-14B correctly selects Q. Token-level interventions reveal how chat membership shapes the representation of the venue and how E's name in the question cues retrieval of the earlier message in which E agrees to Q (Fig.~\ref{fig4}b and Supplementary Fig.~\ref{sf4}b,d). Across second-order questions whose answers differ from the latest value, blocking attention from the question to the relevant messages reduces accuracy from 99\% to 45\% (95\% CI after intervention, 36--54\%), whereas blocking attention to matched control messages has little effect. Llama-3.1-8B and both Gemma 4 models also show evidence-specific declines (Fig.~\ref{fig4}c and Supplementary Fig.~\ref{sf4}c,e).

We next examine whether additional perspectives recruit further retrieval stages. In Qwen2.5-14B, exchanging activations between questions about different people in the same conversation reveals that evidence reaches the answer position within a similar range of layers from second to fifth order. We detect no additional retrieval stage at higher orders (Supplementary Fig.~\ref{sf4}a). When several perspectives must be combined, incorrect answers often reflect the belief of a single person in the chain (Fig.~\ref{fig4}d and Supplementary Fig.~\ref{sf5}). We therefore test whether writing down an intermediate judgement allows the model to use its content in subsequent reasoning, drawing on interventions in written reasoning traces~\cite{lanham2023measuring}. In Qwen3-14B, replacing the model's reasoning trace with equally long filler or reasoning from another question removes much of the accuracy gain. Changing a venue in an intermediate step redirects the final answer to the substituted venue in 77\% of 30 edited traces on questions requiring multiple perspectives (Supplementary Fig.~\ref{sf6}d,e).

In \methodname{}, a structured memory preserves the evidence from each exchange for use across subsequent judgements. We examine separately how the contents of this memory and the order in which it is read contribute to accuracy. At approximately 500 messages, replacing the interpreted event record with the reference record corrects all 29 remaining errors across 2,050 belief questions (Supplementary Fig.~\ref{sf7}c). We then hold the original message interpretations fixed and vary how the resulting state is read (Fig.~\ref{fig4}e and Supplementary Fig.~\ref{sf7}b). The different readouts perform similarly when the latest value supplies the answer. They diverge when multiple perspectives are required and the most recent value jointly witnessed by all named participants does not provide the answer. Following the specified order of attribution yields 92\% accuracy, compared with 48\% when the chain is reversed and 0\% when only the innermost person's view is used.

\paragraph{Mental world modelling for human reasoning}

Written records can supplement working memory and support reasoning through the operations they make available~\cite{zhang1994representations}. We translate the state maintenance and ordered perspective composition of \methodname{} into a note-taking procedure to examine how people reason about other minds with limited time and memory. In an initial study lasting approximately 30--45 minutes, 81 adults read a 100-message conversation from \benchname{} under the same reading rules as the language models. Participants work without notes, take notes freely or receive a structured template derived from the mental world model (Fig.~\ref{fig5}a and Supplementary Fig.~\ref{sf8}a). The template guides readers to record each change of plan and who witnesses it, then filter this record through successive perspectives when answering a question. Free notes range from chronological event logs to records of how the plan evolves within each chat. Among the 24 template users, those who construct no message table ($n=9$) and those who record message visibility alone ($n=11$) answer a mean of 1.6 and 1.7 of nine higher-order questions correctly, respectively. The four who also filter the evidence in the order of attribution average 4.5 correct answers (Supplementary Fig.~\ref{sf9}b).

A similar form of structured memory emerges spontaneously among readers given no instruction in how to organise their notes. In a second cohort of 98 free-note participants, 13 independently construct a message table linking successive updates to the people who witness them. These readers outperform the remaining 85 at every order of attribution, achieving 92\% accuracy at both first and second order (Fig.~\ref{fig5}b). Across the three initial conditions, accuracy falls most sharply between second and third order, from approximately 80\% to 20--30\%. Readers who spontaneously construct a table achieve 56\% accuracy at third order and 38\% at fourth order, approaching the performance of a further 21 participants who receive the completed table and are taught to filter it one perspective at a time (60\% and 41\%, respectively). The largest difference emerges at fifth order, where accuracy reaches 43\% with the completed table and instruction, compared with 21\% among spontaneous table users and 10\% among the remaining free-note readers (Supplementary Fig.~\ref{sf8}b and Supplementary Table~6).

On matched questions, structured memory is associated with more accurate higher-order judgements in both people and language models (Fig.~\ref{fig5}c). Human accuracy on the six first- and second-order questions is approximately 80--90\% across the initial conditions, and several language models answer all six correctly. On the nine third- to fifth-order questions, human accuracy reaches 16\% without notes, 24\% with the structured template and 48\% with the completed table and instruction. Within each of the two subsequent cohorts, higher-order accuracy is approximately twice as high among readers whose notes reflect the corresponding operation of \methodname{}. Readers who spontaneously construct a message table outperform their peers (38\% versus 21\%), as do those who apply successive filtering to a completed table compared with those who do not (55\% versus 27\%) (Supplementary Fig.~\ref{sf9}b,d). On the same nine questions, GPT-5.6-luna answers four correctly when answering directly, six with additional reasoning and all nine with \methodname{}. Substituting the latest information for the attributed belief accounts for 24--34\% of human errors on higher-order questions and 11--40\% of direct model errors across belief questions (Fig.~\ref{fig5}d).

The written records of successful participants reveal a closer correspondence with \methodname{} in both the organisation of memory and the intermediate steps of reasoning. The only participant in the second free-note cohort to answer all nine higher-order questions correctly spontaneously records the same sequence of updates, values and audiences that \methodname{} preserves in its shared state (Fig.~\ref{fig5}e). Two participants given the completed table and instruction also answer all nine questions correctly. For one of them, we trace how the same record supports two third-order judgements that differ in the order of attribution (Fig.~\ref{fig5}f). Following the chain $(\mathrm{A},\mathrm{B},\mathrm{D})$ leaves message 42 as the latest relevant evidence, whereas following $(\mathrm{B},\mathrm{A},\mathrm{D})$ leaves message 10. At every step of both judgements, the participant retains exactly the same messages as \methodname{}. These observations reveal a computational basis shared by human reasoning and the mental world model. A single record of who witnessed each event can support multiple judgements about other minds, with each successive perspective determining which evidence remains available to the next.

\begin{figure}[!tp]\centering
\includegraphics[width=\textwidth,height=0.85\textheight,keepaspectratio]{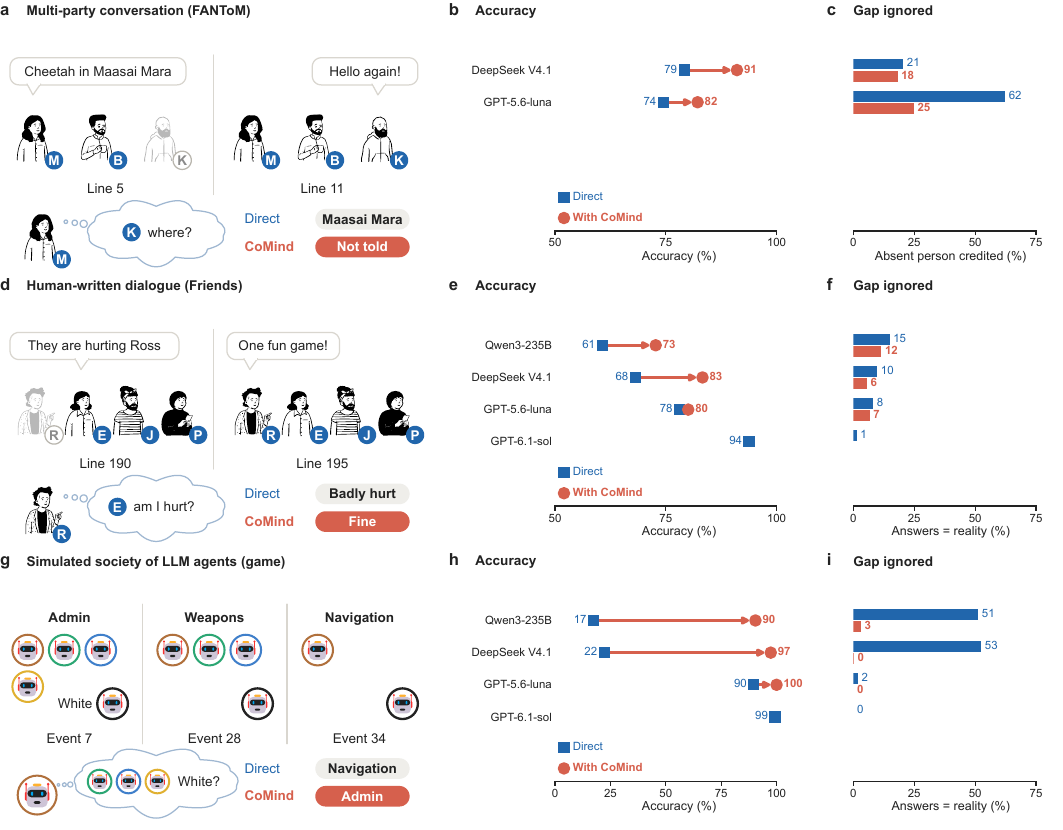}
\caption{\textbf{Mental world modelling improves perspective tracking across social settings.}
Each row shows an example interaction (left), belief-related task accuracy (middle) and the percentage of responses that overlook differences in information access (right). Filled and open name tags indicate participants who witness or miss an event, respectively. Dialogue is paraphrased.
\textbf{a--c}, Multi-party conversations from FANToM. Kristopher (K) misses Miranda's (M) account of a cheetah sighting (\textbf{a}). Accuracy on 3,006 questions about beliefs, answerability and information access across 179 conversations (\textbf{b}) and the percentage of responses attributing missed information to absent participants on 390 relevant belief questions (\textbf{c}).
\textbf{d--f}, Human-authored dialogue from \emph{Friends}. Emily (E) comments on Ross's (R) condition while he is out of earshot (\textbf{d}). Accuracy on 356 questions from 24 held-out episodes (\textbf{e}) and the percentage of responses matching the answer derived from the full transcript without accounting for individual information access (\textbf{f}).
\textbf{g--i}, Multi-agent gameplay. Coloured rings identify players encountering White at successive locations (\textbf{g}). Accuracy on 419 first- to fourth-order belief questions across 146 games (\textbf{h}) and the percentage of responses giving the target player's actual final location (\textbf{i}). \methodname{} uses an executor adapted to the game's event log.
The accuracy axis starts at 50\% in \textbf{b} and \textbf{e} and at 0\% in \textbf{h}.
}
\label{fig6}
\end{figure}

\subsection{Mental world modelling generalises to naturalistic social interactions}
\label{sec:real}

We examine whether \methodname{} can track diverging perspectives across three naturalistic settings in which the model observes the full interaction but individual participants experience only part of it. In FANToM, participants join and leave multi-party conversations, so the timing of each exchange determines who witnesses it~\cite{kim2023fantom}. For example, Miranda tells the group that she saw a cheetah in the Maasai Mara while Kristopher is absent (Fig.~\ref{fig6}a). Asked where Miranda thinks Kristopher believes she saw the cheetah, the base model gives the actual location, whereas \methodname{} correctly infers that Miranda believes Kristopher does not know. Across 3,006 questions about beliefs, answerability and information access from 179 conversations, \methodname{} raises accuracy from 79\% to 91\% for DeepSeek-V4.1-Flash and from 74\% to 82\% for GPT-5.6-luna (Fig.~\ref{fig6}b). On 390 belief questions involving participants who miss relevant exchanges, the proportion of responses attributing the missed information to them falls from 21\% to 18\% and from 62\% to 25\%, respectively (Fig.~\ref{fig6}c).

In human-authored dialogue, the remark that most clearly reveals one character's belief may be precisely the one another character misses. In a scene from \emph{Friends}~\cite{chen2016character}, Emily says that Ross is being hurt while he is out of earshot. Ross later tells the group that he is enjoying the game. When asked what Ross thinks Emily believes about his condition, the base model answers that he is badly hurt, reflecting Emily's earlier remark. With \methodname{}, the model correctly infers that Ross thinks Emily believes he is fine (Fig.~\ref{fig6}d). Across 356 questions from 24 held-out episodes, accuracy rises from 61\% to 73\% for Qwen3-235B, from 68\% to 83\% for DeepSeek-V4.1-Flash and from 78\% to 80\% for GPT-5.6-luna (Fig.~\ref{fig6}e). All three models also give fewer responses consistent with treating the full transcript as available to every character (Fig.~\ref{fig6}f).

In multi-agent gameplay, players' own actions determine whom they encounter and what they learn about one another over time. In the seven-agent game shown in Fig.~\ref{fig6}g, Brown, Green, Blue and Yellow encounter White together in Admin. Yellow is absent when White later appears in Weapons, and only Brown is with White when the game ends in Navigation. Asked where Brown thinks Green thinks Blue thinks Yellow believes White is, DeepSeek gives White's actual location, Navigation, and Qwen3 gives Weapons, the correct answer one level earlier in the attribution. With \methodname{}, both recover the fourth-order answer, Admin. Across 419 first- to fourth-order questions from 146 games, accuracy rises from 17\% to 90\% for Qwen3-235B, from 22\% to 97\% for DeepSeek-V4.1-Flash and from 90\% to 100\% for GPT-5.6-luna (Fig.~\ref{fig6}h). For Qwen3 and DeepSeek, the proportion of responses giving the target player's actual final location falls from 51\% to 3\% and from 53\% to 0\%, respectively (Fig.~\ref{fig6}i).

Across all eight model-task comparisons, \methodname{} improves accuracy and reduces responses that overlook differences in information access. The largest gains occur in gameplay, where two open models equipped with \methodname{} match or approach the accuracy of frontier models answering directly. The ability to maintain and reuse models of other minds offers a practical route for large-scale social simulation, where agents repeatedly reason about one another as their experiences diverge.

\section{Discussion}\label{sec3}

Our findings frame long-term ToM as continual mental world modelling. Extending sequential state estimation from the external world to other minds~\cite{baker2017,gmytrasiewicz2005} requires an agent to track both who learns of an event and what others know about who has learned of it. When a colleague learns privately that a meeting has moved, the new message indicates where she expects to go. The organiser, unaware that the message has reached her, may still expect her at the original venue. Moving from a lower-order to a higher-order judgement can thus shift the relevant evidence from a recent message back to an earlier invitation. A central challenge for continual learning in social settings is therefore to preserve earlier information whose relevance depends on the perspective a future judgement requires~\cite{wang2023adaptability}. The correspondence between participants' written notes and \methodname{} suggests a shared computational basis for social intelligence. Recording who witnesses each event as it occurs allows a reasoner to select the relevant evidence later, once the required sequence of perspectives is known.

The importance of how a reasoner selects evidence becomes apparent when accurate retrieval leads to an incorrect judgement. Our interventions on \benchname{} show that a question can cue evidence associated with a single person. When several perspectives must be combined, incorrect answers often reflect the belief of an individual in the chain. In \methodname{}, each successive perspective constrains the evidence available to the next. On questions for which jointly witnessed information is insufficient, reversing the perspective order reduces accuracy from 92\% to 48\% even when the interpreted events remain fixed. The ability to derive different judgements from the same record also reduces the cost of reasoning over long interactions. Processing the full history for each question becomes increasingly costly as unrelated exchanges accumulate, while competing information can interfere with earlier evidence. By maintaining a shared state as events unfold, \methodname{} reduces both repeated processing and interference. At approximately 500 messages, accuracy with the same base model rises from 69.4\% to 98.6\% while token use per question falls by 72\%, including state maintenance.

The ability to reuse social experience selectively has direct implications for long-term personalisation in AI. An assistant may infer from a user's repeated refusal of morning appointments that they prefer afternoons. If the user privately explains that a temporary obligation prevented morning meetings and has since ended, the assistant can revise its recommendations while recognising why colleagues who witnessed only the refusals might still suggest afternoons. Understanding individuals in a social context therefore requires distinguishing what an AI system has learned from what others have reason to believe. Our naturalistic evaluations capture one aspect of this distinction. Across multi-party conversations, human-authored dialogue and multi-agent gameplay, \methodname{} consistently reduces responses that overlook differences in information access. Extending mental world modelling to preferences, values and personality traits would further require learning which observations reflect enduring characteristics and which remain informative only under particular circumstances.

For cognitive science, a central question is how people track diverging perspectives with limited time and working memory~\cite{griffiths2015resources}. Consider an extension of the classic Sally-Anne task~\cite{baroncohen1985}. If Sally privately learns where Anne moved the object, her false belief is resolved, yet Anne may still expect her to search in the original location. A record of who witnessed each event can support both judgements, and externalising that record makes intermediate reasoning steps observable~\cite{zhang1994representations}. In our human pilot, participants who spontaneously construct such records achieve nearly twice the higher-order accuracy of their peers, as do those who apply ordered filtering to a completed record. Individual notes reveal a closer correspondence with \methodname{}. One participant independently reproduces the model's organisation of events, values and audiences. Another retains exactly the same messages as the model at every step of two judgements that differ in perspective order. The reciprocal value of NeuroAI~\cite{zador2023catalyzing} lies in how cognitive principles guide AI design and, in turn, yield computational predictions about human reasoning that can be tested at the level of individual judgements.

The broader significance of long-term ToM for human intelligence lies in how individual models of other minds help groups use distributed knowledge. The ability to combine knowledge and skills acquired through different experiences extends the range of problems humans can solve~\cite{tomasello2005sharing}. Yet a group may possess all the information needed to solve a problem and still overlook a crucial observation if its witness assumes that everyone else already knows it. By continually revising their understanding of one another, group members can recognise whom to consult, what to share and when a misunderstanding calls for clarification~\cite{woolley2010,engel2014}. Each exchange in turn changes what individuals know and what they expect one another to know, shaping how knowledge flows through the group in subsequent encounters. Efficient mental world modelling offers a framework for studying how social intelligence develops through repeated interactions among human and artificial agents~\cite{park2023generative,brinkmann2023machine}. Over time, the ability of individuals to learn about one another may expand what they can learn and achieve together.

Several directions remain open for research on long-term ToM. First, we focus on beliefs whose changes can be traced to identifiable evidence. Extending the framework to goals and intentions would require inferring what a person hopes to achieve while accounting for what they believe is possible~\cite{baker2009,baker2017}. Second, the controlled benchmark draws on one family of interactions, and the matched human--model comparison follows a single conversation from an observer's perspective. Varying memory demands and filtering procedures within the same task could establish how each operation contributes to human reasoning under resource constraints. Interactive studies could further examine how people and AI agents act on their attributions and thereby shape what their partners learn next. Third, extending our human studies beyond Chinese and English would allow us to examine how linguistic and cultural conventions shape what people communicate explicitly and what they expect others to infer. A revealing test of social intelligence in humans and machines may be whether an agent's growing understanding of its partners helps them understand one another.

\section{Methods}\label{sec4}

\paragraph{Mental world modelling as sequential state estimation}

A mental world model maintains and revises the mental states an agent attributes to others. We distinguish the latent state being estimated, $z_t$, from the internal memory state, $s_t$, that supports these estimates. For a perspective $p$, let $o_t^p$ denote the evidence newly available at step $t$ and $b_t^p(z)$ the probability assigned to $z_t=z$ given the evidence accumulated through that step. For a discrete latent state with Markov dynamics and a state-dependent observation likelihood, the Bayesian filtering update is
\begin{equation}
    b_t^p(z)
    \propto
    L_p(o_t^p \mid z)
    \sum_{z'} K(z \mid z',u_{t-1})\,b_{t-1}^p(z').
    \label{eq:shared_filter}
\end{equation}
The transition model $K$ predicts the current state distribution from the previous estimate, conditional on a known external action $u_{t-1}$ where applicable. The likelihood $L_p$ weights this prediction by how well each possible state explains the new evidence~\cite{kaelbling1998,ha2018}. Normalising over $z$ gives the updated distribution.

For world modelling, $z_t$ describes the external environment and $p=\varnothing$ denotes the modelling agent's own perspective. Estimating another person's belief about the same environment uses the observations that person is taken to have received. The same formulation can accommodate goals and intentions by defining $z_t$ over possible goals or intentions and treating observed behaviour as evidence about them~\cite{baker2009,baker2017}. The target of inference determines what is estimated, and the perspective determines which evidence informs the estimate (Fig.~\ref{fig1}b).

The shared memory state $s_t$ encodes the relevant evidence and relationships between perspectives immediately before the agent receives observation $o_t$. An update policy $\pi$ selects an internal action $a_t$ specifying which perspectives to revise and how. The memory dynamics are
\begin{equation}
    a_t \sim \pi(\cdot \mid s_t,o_t),
    \qquad
    s_{t+1} \sim T(\cdot \mid s_t,a_t),
    \label{eq:mental_dynamics}
\end{equation}
where $T$ describes the transition between states. The external action $u_{t-1}$ conditions the latent-state dynamics $K$, whereas the internal action $a_t$ revises the agent's representation through $T$. Processing $o_t$ therefore produces the memory state $s_{t+1}$ from which the updated estimates $b_t^p$ are read.

For higher-order attributions, the evidence available to one person is itself inferred from another's perspective~\cite{gmytrasiewicz2005}. Let $p=(p_1,\ldots,p_k)$ denote a chain of perspectives ordered from the outermost to the innermost attribution. We write $H_t^\varnothing$ for the modelling agent's event history through step $t$ and $H_t^p$ for the corresponding history under perspective $p$. Appending participant $i$ to the chain gives
\begin{equation}
    H_t^{p\cdot i}=O_i(H_t^p),
    \qquad
    H_t^{(p_1,\ldots,p_k)}
    =(O_{p_k}\circ\cdots\circ O_{p_1})(H_t^\varnothing).
    \label{eq:perspective_history}
\end{equation}
The operator $O_i$ determines what participant $i$ is taken to have observed given the input history and the rules governing information access~\cite{hu2023jp,baltag1998,vanditmarsch2007}. For example, $H_t^{(\mathrm{B},\mathrm{E})}$ contains what B takes E to have observed. Each operator acts on the history supplied by the preceding perspective, so changing their order can change the evidence supporting a judgement.

In \methodname{}, a language model interprets each message or system notice as an event $e_t=\phi(o_t)$, recording its content, speaker and, where applicable, the source of a forward or the target of a claim. A program compiled from the reading rules $\mathcal{R}$ instantiates Eq.~\eqref{eq:mental_dynamics} through the deterministic update
\begin{equation}
    a_t=g_{\mathcal{R}}(s_t,e_t),
    \qquad
    s_{t+1}=F(s_t,a_t),
    \label{eq:mental_state_update}
\end{equation}
where $g_{\mathcal{R}}$ specifies edits to the affected views and their links, and $F$ applies those edits (Fig.~\ref{fig1}c). Each view in $s_{t+1}$ represents a perspective history $H_t^p$, with a link labelled by participant $i$ leading to the view for $p\cdot i$. Chains with identical histories share a stored view. In \benchname{}, the reading rules determine the most recent applicable value of the queried variable in $H_t^p$, yielding a point-mass estimate when the value is uniquely determined. Following different perspective chains through the same state can therefore yield different answers (Fig.~\ref{fig2}b).

\paragraph{Reading rules and reference answers}

Each conversation in \benchname{} consists of messages exchanged across group and private chats by five participants labelled A--E. Messages specify their index, sender and chat. System notices announce chat creation, changes in membership or online status, and message retractions. Human participants and language models receive the same nine reading rules.

\begin{enumerate}
    \item Only current members have direct access to a chat's messages and notices.
    \item Members read messages when they are sent unless marked as offline. When a member returns online, a notice specifies which messages they read.
    \item All current members see each system notice in their chat and know that the other members see it.
    \item Participants adopt new information they read about the matter under discussion and retain the resulting belief until they read an update.
    \item Participants accept claims they read, including claims about others' knowledge, and take the speaker to believe them. Claims may be false.
    \item Joining a chat does not grant access to earlier messages.
    \item Participants who see a retraction know that the message is void. Those who read the original message remember its content.
    \item A forward conveys one message, its original sender and its source chat. It reveals neither other messages in the source chat nor who read the original. Members of the source chat learn the destination only if they see the forward.
    \item For chats they do not belong to, participants infer membership and online status from the initial membership and the notices they have seen. They assume that members read each message unless a notice indicates that a member is offline or has left.
\end{enumerate}

We compute reference answers using a symbolic executor that applies these rules to the reference event records. For a question at time $t$, the executor constructs the perspective history $H_t^p$ according to Eq.~\eqref{eq:perspective_history}. At each successive level, it retains the events that the next participant is taken to have witnessed and incorporates information implied by explicit claims about that participant's knowledge.
For each belief question, the executor returns the most recent applicable value in $H_t^p$ and records the determining event, defined as the last event that changed the attributed value. Requiring a shorter perspective chain to reproduce both the answer and its determining event allows us to distinguish reliance on the same evidence from coincidentally identical answers. We verify the executor using 24 unit tests.

\paragraph{Benchmark construction and validation}

We generate \benchname{} conversations programmatically from a common sequence of events. A group establishes an initial plan in the main chat. The participant at the innermost level of the target attribution leaves this chat but remains in a side chat, where the plan is revised. A private forward conveys the revision to another participant without informing the original sender. Further revisions occur as participants leave the main chat, form a subgroup and exchange private messages. The innermost participant eventually learns the final plan in a private exchange. Each case contains either one forward or two forwards delivered in the same or reverse order relative to the original messages.

We render these events as chat messages using templates and add everyday exchanges to produce five versions of each conversation, ranging from approximately 100 to 500 messages. The belief-relevant events, their order and their audiences remain fixed across versions. Each version contains the same 60 questions, probing beliefs at successive time points and orders, shorter chains within a longer attribution and different orderings of the same participants. Control questions assess the current world state, memory and information access. The generator constructs and labels the distractors, and the symbolic executor recomputes the reference answers for each version.

The main fifth-order question in each case must satisfy four criteria. First, both the answer and its determining event must change at each successive level of attribution. Second, removing the determining event must change the answer. Third, reordering the perspectives preceding the innermost participant must change the answer. Fourth, each of 11 deterministic shortcut rules must fail on the question. We additionally evaluate five shortcuts based on forwarded messages across the retained cases (Supplementary Fig.~\ref{sf1}a,b).

Human reviewers flag unnatural or ambiguous messages and questions and revise the conversations where necessary. We recompute reference answers after each edit. Two reviewers assess an overlapping set of 1,680 questions from 28 cases, allowing us to quantify agreement using percentage agreement and Cohen's $\kappa$ (Supplementary Fig.~\ref{sf1}c). The reviewed order of a belief question counts the levels of attribution at which the answer or its determining event changes and can therefore be lower than the number of people named (Fig.~\ref{fig2}c). Of the 79 cases submitted for review, we evaluate the first 50 for which review is completed. At each length, these cases contain 3,000 questions, including 2,050 belief questions distributed across orders one to five (850, 521, 374, 255 and 50, respectively).

For the length stress test, we extend five conversations to approximately 4,000 messages by inserting unrelated exchanges among participants present in the relevant chats. We preserve all messages from the 500-message versions and verify that the reference answers to all 205 belief questions remain unchanged (Supplementary Fig.~\ref{sf3}d). Separate experiments examine interference by varying the amount, content, format and position of intervening material. We add unrelated files or introduce competing information about another plan through files or chat messages. To assess positional effects, we place competing information before the determining event, immediately after it, midway between that event and the question, or immediately before the question. These manipulations preserve the reference answers and their determining events (Fig.~\ref{fig3}f,g and Supplementary Fig.~\ref{sf3}f).

\paragraph{Question classification}

We distinguish the reviewed order of a belief question from the number of perspectives required to recover its answer. The reviewed order counts the levels of attribution at which the answer or its determining event changes. A perspective can leave both unchanged at one level yet restrict the evidence available at subsequent levels. Conversely, a shorter chain of perspectives may suffice to recover the final answer from the same evidence.

Let $p$ denote the ordered chain of participants named in a question, $v_t(p)$ its reference answer at time $t$ and $d_t(p)$ its determining event. We first identify questions for which the latest value of the queried variable at time $t$ supplies the answer. For the remaining questions, we define the number of perspectives required as the length of the shortest subchain that preserves both the answer and its determining event,
\begin{equation}
    k_{\min}(p,t)
    = \min\bigl\{\,\lvert q\rvert : q\preceq p,\ 
      v_t(q)=v_t(p),\ d_t(q)=d_t(p)\,\bigr\},
    \label{eq:min_key}
\end{equation}
where $q\preceq p$ denotes a non-empty, order-preserving subchain of $p$, including $p$ itself, and $\lvert q\rvert$ is its length.

Questions with $k_{\min}=1$ can be answered from a single person's perspective. For those requiring multiple perspectives, we distinguish whether the most recent value jointly witnessed by all participants named in the question supplies the answer (Fig.~\ref{fig3}b and Supplementary Fig.~\ref{sf1}b). We separately identify order-swap questions for which another question at the same point in the same conversation names the same participants in a different order and has a different reference answer (Fig.~\ref{fig3}c). The symbolic executor performs these classifications and computes the answers supplied by the shortcut rules.
To assess how the number of required perspectives relates to direct-answering accuracy, we fit a logistic regression for language models, including reviewed order and $k_{\min}$ as predictors. The analysis covers the 982 belief questions whose reference answers differ from the latest value. We obtain 95\% confidence intervals from 500 bootstrap resamples of conversations (Supplementary Fig.~\ref{sf2}b).

\paragraph{Models and evaluation}

We evaluate representative language models under direct answering (Supplementary Table~\ref{tab:models}) through an OpenAI-compatible relay, with temperature set to 0 and reasoning effort to \texttt{none}. The relay reports zero reasoning tokens under these settings. Each request contains the reading rules, the conversation up to the time specified in the question and the question with its labelled options. The model returns its selected option in JSON format. We submit each question independently. In a separate condition, GPT-5.6-luna receives the full conversation and all 60 questions, each marked with its time point, in a single request (Supplementary Table~\ref{tab:onecall}).

At approximately 500 messages, we compare direct answering with \methodname{} across open and proprietary language models (Fig.~\ref{fig2}d). Asterisks indicate evaluations on subsets of cases. We evaluate GPT-5.6-luna with medium reasoning effort on the full set and conduct additional comparisons of reasoning effort and structured note-taking on subsets of 10--20 cases (Figs.~\ref{fig2}d,e and~\ref{fig3}c). The note-taking prompt instructs the model to record who witnesses each relevant message and filter the resulting record in the order of attribution.

We use GPT-5.6-luna as the common base model for comparisons of prompting-based, ToM-based and memory-based methods. Chain-of-thought prompting asks the model to write out its reasoning~\cite{wei2022cot}, while few-shot prompting provides worked examples from other conversations~\cite{brown2020gpt3}. Reasoning-effort comparisons vary the corresponding API setting. The three ToM baselines are SymbolicToM~\cite{sclar2023symbolictom}, SimToM~\cite{wilf2024simtom} and RecToM~\cite{lei2026rectom}. The memory-based methods process messages in order of arrival and answers from the memory available at the specified time point. Truncation retains the 20 most recent messages, retrieval-augmented generation selects messages by embedding similarity to the question~\cite{lewis2020rag}, GraphRAG constructs and queries an entity graph~\cite{edge2024graphrag}, and summary memory maintains a running summary of the conversation~\cite{wang2025recursively}. The full-context baseline receives all messages up to the same time point.

We compare GPT-5.6-luna answering directly and with \methodname{} across all five conversation lengths. The length stress test evaluates direct answering by GPT-5.6-luna, GPT-4o-mini, Gemini-2.5-Flash-Lite and Qwen3-4B on five conversations extended to approximately 4,000 messages (Supplementary Fig.~\ref{sf3}d). The mechanistic analyses use locally hosted models and the original 100-case release of \benchname{}. Evaluation procedures for the naturalistic social interactions are described below.

We report mean token use, API cost and summed API call time per question. Token counts include input and generated tokens, with reasoning tokens counted once in the generated total. We calculate API costs from the relay's token counts and rates (Supplementary Table~\ref{tab:models}). For methods that maintain a shared state, we count the calls used to construct and update that state once per conversation, together with any calls required to answer individual questions. We divide the totals by the number of questions evaluated. Summed call time includes calls executed in parallel and therefore measures aggregate processing time (Supplementary Table~2).

\paragraph{Implementation and ablations}

\methodname{} implements the update in Eq.~\eqref{eq:mental_state_update} by storing each distinct perspective history once and linking views through the participants to whom they are attributed (Supplementary Fig.~\ref{sf7}a). A query follows these links in the order of attribution, with no preset limit on chain length. Each view records both when an event occurs and when it becomes available from that perspective. A forwarded message can therefore inform judgements from the time it is received, even when it concerns an earlier event. The root view stores the world-level history $H_t^\varnothing$, recording that a claim was made without assuming that its content is true.

We compile the nine reading rules into an executable program without access to the reference executor. We test the program on randomly generated short conversations and resolve discrepancies by examining the individual rules involved. To assess reproducibility, we compare the main program (\texttt{base7}) with three independent compilations on the same interpreted event records from 50 conversations of approximately 100 messages each (Supplementary Table~\ref{tab:compile}). During evaluation, the language model re-examines messages identified as determining an answer for at least one perspective. Each question is converted into a belief, change, choice or information-access query that the compiled program evaluates at the specified time point.

To isolate the contribution of ordered perspective composition, we hold the interpreted event record fixed and vary how the shared state is read. Alternative readouts reverse the perspective chain, retain only its endpoints, use the outermost or innermost person's view alone, or return the latest value. We also evaluate a readout that applies the innermost person's update rule to evidence accessible to everyone in the chain, including forwarded messages they each receive (Fig.~\ref{fig4}e and Supplementary Fig.~\ref{sf7}b).

Separate ablations examine the contribution of event interpretation. We omit the second reading or replace the interpreted event record with the reference record. To assess sensitivity to interpretation errors, we randomly select 0\%, 5\%, 10\% or 20\% of value-bearing messages in the reference record and either replace their values with alternative candidates or remove the values before execution. We average accuracy over five random selections at each level (Supplementary Fig.~\ref{sf7}b--d).

\paragraph{Mechanistic analyses of language models}

We examine how language models retrieve and combine evidence when answering belief questions. The main analyses use the original 100-case release of \benchname{} at approximately 100 messages, with attention-blocking and probing analyses repeated at approximately 500 messages. We score answers using the logits assigned to the option labels. We specify the hypotheses and decision criteria before the main interventions. Model configurations, item counts and selection criteria are provided in Supplementary Table~\ref{tab:models}.

To locate person-specific evidence retrieval~\cite{prakash2025lookback}, we block attention from question tokens to evidence messages within a sliding window of transformer blocks. Control interventions block attention to an equal number of matched messages. We express window position relative to model depth to compare architectures (Fig.~\ref{fig4}c). We also block attention from the position that predicts the answer label and examine the contributions of individual attention heads, testing seven selected heads jointly on held-out questions (Supplementary Fig.~\ref{sf4}c,e).

To trace how evidence reaches the answer, we transfer residual-stream activations between paired model runs, one transformer block at a time~\cite{meng2022rome}. The pairs differ in chat membership or in the perspectives named in the question. We intervene at individual participant labels, across the question or at the position that predicts the answer label, and measure how often the prediction switches to the donor's answer (Fig.~\ref{fig4}a,b and Supplementary Fig.~\ref{sf4}a,b,d,f). In a separate intervention, we transfer activations from a run that answers correctly when given the reference perspective to a run that answers incorrectly.

We examine which belief values are represented in the residual stream using multinomial logistic probes with five-fold cross-validation grouped by conversation. Distributed alignment search~\cite{geiger2024das} identifies low-dimensional subspaces at the answer position in which we exchange activations between paired runs and measure the resulting changes in prediction.

To distinguish reliance on an individual's belief from a preference for recent information, we introduce a new value into matched conversations while preserving the reference answer. At second and third order, two participants outside the queried chain introduce the new value, so that it differs from every chain member's belief. At fourth and fifth order, two participants within the chain introduce it, allowing the latest value to coincide with individual beliefs (Supplementary Fig.~\ref{sf5}d).

We test how written intermediate judgements contribute to subsequent reasoning in Qwen3-14B~\cite{lanham2023measuring}. We truncate reasoning traces at different token budgets or replace them with length-matched filler or reasoning from another question. We also substitute an incorrect value for an intermediate belief and allow the model to continue reasoning, comparing its final answer with those obtained from the original trace (Supplementary Fig.~\ref{sf6}).

\paragraph{Human experiments}

We translate two operations of mental world modelling, maintaining a record of who witnesses each event and filtering this record through successive perspectives, into a note-taking procedure. We examine whether participants spontaneously organise information in this way and how they use the procedure when it is explicitly taught (Fig.~\ref{fig5}).

We recruit adult participants through Credamo in separate batches without random assignment. In the initial experiment, 81 participants read a human-reviewed, 100-message conversation from \benchname{} under the same reading rules as the language models. The experiment lasts approximately 30--45 minutes and comprises eight practice questions followed by 18 test questions. Participants work without notes ($n=29$), take notes freely ($n=28$) or use a structured template derived from \methodname{} ($n=24$). The matched human-model comparison uses 15 belief questions, six of first or second order and nine of third to fifth order (Fig.~\ref{fig5}a--c).

The template guides participants to record the index and value of each belief-relevant message, who witnesses it and whether it is forwarded. To answer a question about what A thinks B believes, participants first retain the messages visible to A and then those that A takes B to have seen. They repeat this operation for each successive perspective and select the value in the latest remaining row. Before the experiment, we verify that this procedure recovers the reference answer for every queried perspective chain and time point in the conversation.

Participants in the two note-taking conditions submit photographs of their notes. We exclude blank, unrelated or unreadable submissions, photographs of the screen and submissions flagged as potentially AI-generated. One coder with access to participants' scores classifies the notes according to how information is recorded and used. We distinguish records of message visibility from records that also show successive filtering in the order of attribution (Fig.~\ref{fig5}a and Supplementary Fig.~\ref{sf9}a,b).

To examine the spontaneous organisation of external memory, a second cohort of 98 participants completes the free-note condition using the same questionnaire. We classify notes as a self-generated message table when they link successive belief-relevant messages to the participants who witness them. Two language-model coders independently classify the notes without access to participants' scores or experimental conditions, with a third coder resolving disagreements (Supplementary Fig.~\ref{sf9}c).

To examine ordered perspective filtering separately from record construction, a further group receives the completed message table alongside the conversation up to each question's time point. Participants practise crossing out rows one perspective at a time in two training rounds before answering the nine higher-order questions. Four questions are preceded by a request to identify the latest remaining row. We retain 21 of 28 submissions after excluding unreadable, unrelated or potentially AI-generated photographs. One coder with access to participants' scores records whether the notes show successive filtering (Supplementary Fig.~\ref{sf9}d).

We compare human and model accuracy by belief order on matched questions. For the error analysis, we classify incorrect responses according to whether they select the latest value, indicate insufficient information or select another option (Fig.~\ref{fig5}d). We also compare participants' written records with the event histories maintained by \methodname{} and, where successive filtering is visible, compare the messages retained at each step of an attribution (Fig.~\ref{fig5}e,f). Comparisons across recruitment batches and note-taking strategies are descriptive. Supplementary Figs.~\ref{sf8} and~\ref{sf9} and Supplementary Tables~5 and~6 report recruitment, exclusions, note classification and question-level performance, including additional conditions examining practice and external memory support.

The human experiments were approved by the Science and Technology Ethics Committee of Tsinghua University (Humanities, Social Sciences and Engineering Committee, approval no.~THU-04-2026-0314). All participants took part voluntarily and provided informed consent in advance. Participants were compensated at rates comparable to local average hourly wages.

\paragraph{Evaluation in naturalistic social interactions}

We evaluate \methodname{} in three settings in which the model observes a complete interaction while individual participants have access to different parts of it. In each setting, we compare accuracy with and without \methodname{} using the same base model and quantify responses that overlook differences in information access (Fig.~\ref{fig6}).

For multi-party conversations, we use FANToM~\cite{kim2023fantom}, in which participants enter and leave conversations as information is exchanged. The evaluation comprises 3,006 questions about beliefs, answerability and information access from 300 question sets across 179 conversations. On 390 belief questions concerning participants who miss relevant exchanges, we measure the proportion of responses that attribute the missed information to those participants (Fig.~\ref{fig6}a--c).

For human-authored dialogue, we evaluate 356 questions from 24 held-out episodes of \emph{Friends}, using transcripts from EmoryNLP~\cite{chen2016character}. Annotations identify the variables under discussion, their possible values, who hears each utterance and what speakers state or report. The rules for belief revision extend those of \benchname{} to account for overheard exchanges, deliberate falsehoods, sincere but incorrect statements and reports of other people's beliefs. We measure accuracy and the proportion of responses matching the answer obtained from the full transcript without accounting for each character's access to the dialogue (Fig.~\ref{fig6}d--f).

In multi-agent gameplay, seven language model agents move between rooms and encounter different subsets of the other players. The event log records players' locations and the participants present at each encounter. We derive reference answers from these encounters and adapt the executor of \methodname{} to the game's event log. The evaluation comprises 419 first- to fourth-order questions about players' beliefs concerning one another's locations across 146 games. We also measure the proportion of responses that give the target player's actual final location (Fig.~\ref{fig6}g--i).

\paragraph{Statistics}

Unless otherwise specified, we calculate 95\% confidence intervals from 2,000 bootstrap resamples, using the conversation as the resampling unit for \benchname{}, the episode for \emph{Friends} and the participant for the human experiments. For paired comparisons, we use the same resampled units for both methods. We use the exact McNemar test for paired binary outcomes on the same questions. The logistic regression analysis uses 500 bootstrap resamples of conversations (Supplementary Fig.~\ref{sf2}b), and the reasoning-trace analyses use 95\% Wilson intervals (Supplementary Fig.~\ref{sf6}). We assess agreement between coders using percentage agreement and Cohen's $\kappa$, where applicable. Chance accuracy under uniform guessing is the mean of $1/k_i$ across questions, where $k_i$ denotes the number of response options for question $i$. Sample sizes were determined without a formal statistical calculation.

\paragraph{Use of large language models}

Following GUIDE-LLM~\cite{feuerriegel2026guide}, we report model identifiers, experimental roles and inference settings in Supplementary Table~\ref{tab:models} and the corresponding Methods sections. We use pretrained language models without fine-tuning to evaluate long-term ToM, interpret social interactions, compile reading rules and implement the comparison methods. Language models also assist with dialogue annotation and the classification of participants' notes, and act as players in the multi-agent games. For \benchname{}, a symbolic executor computes reference answers from the event records and reading rules independently of the language models being evaluated. Language models assist with manuscript drafting and editing, and the authors review and verify the text. The code release includes the prompts, reading rules and compiled programs.

\backmatter

\section*{Data availability}
The data supporting the findings of this study will be released at \url{https://github.com/THU-NeuroML/LongTerm_ToM}. The public release of \benchname{} includes the reading rules, generator configuration and reviewed conversations at five lengths, together with the corresponding questions, response options, distractor types, reference answers and determining events. A held-out subset is available on request to limit the risk of training contamination. We also provide model responses, interpreted event records produced by \methodname{}, compiled rule programs and source data for all figures, including the multi-agent gameplay analyses. The multi-party conversation evaluation uses the publicly available FANToM benchmark~\cite{kim2023fantom}. For \emph{Friends}, we provide line identifiers and a script to reconstruct the dialogue from the public corpus~\cite{chen2016character}. Anonymised responses from the human experiments are available without photographs of participants' notes.

\section*{Code availability}
The code used to generate \benchname{}, compute reference answers, implement \methodname{}, evaluate language models and baselines, conduct mechanistic analyses and reproduce all figures will be released at \url{https://github.com/THU-NeuroML/LongTerm_ToM}.

\section*{Acknowledgements}
This work was supported by the NSFC Project (No.~T2622023) and the Beijing Nova Program (No.~202604841279). 

\section*{Author contributions}
Z.W., H.L. and L.W. conceived the project, assisted by S.Y. and Y.Z.
Z.W., H.L. and L.W. designed the computational model.
Z.W. and H.L. performed main experiments.
Z.W., H.L. and L.W. analyzed the results, assisted by S.Y. and Y.Z.
Z.W. and L.W. wrote the manuscript.
All authors discussed the results and revised the manuscript.
L.W. supervised the project.

\section*{Competing interests}
The authors declare no competing interests.

\bibliography{deeptom}

\clearpage

\clearpage
\setcounter{figure}{0}
\renewcommand{\thefigure}{\arabic{figure}}
\renewcommand{\figurename}{Supplementary Fig.}
\ifdefined\theHfigure
  \renewcommand{\theHfigure}{supp.\arabic{figure}}
\fi


\clearpage
\begingroup
\renewcommand{\tablename}{Supplementary Table}
\makeatletter
\setlength{\@fptop}{0pt}
\setlength{\@fpsep}{8pt}
\setlength{\@fpbot}{0pt plus 1fil}
\makeatother

\newcommand{\STbody}[3]{%
  \fontsize{#1}{#2}\selectfont
  \setlength{\tabcolsep}{#3}%
  \renewcommand{\arraystretch}{1.04}}

\newcommand{\STwide}[1]{%
  \multicolumn{3}{>{\raggedright\arraybackslash}
  p{\dimexpr.60\textwidth-7pt\relax}@{}}{#1}}

\newcommand{\STgroup}[2]{%
  \multicolumn{#1}{@{}l@{}}{\textit{#2}}}


\begin{table}[!p]
\caption{\textbf{Language models, evaluation settings and API rates.}
We compare direct answering with \methodname{} on \benchname{} for all five main models. Input and output rates are in US dollars per million tokens and were available only for these models. Reporting follows GUIDE-LLM items B.1--B.5~\cite{feuerriegel2026guide}.}
\label{tab:models}
\centering
\STbody{8}{10.4}{3.5pt}

\begin{tabular}{@{}>{\raggedright\arraybackslash}p{.40\textwidth}%
                    >{\raggedright\arraybackslash}p{\dimexpr.60\textwidth-78pt\relax}%
                    >{\raggedleft\arraybackslash}p{24pt}%
                    >{\raggedleft\arraybackslash}p{33pt}@{}}
\toprule
\textbf{Main API models}
& \textbf{Selected evaluations}
& \textbf{Input}
& \textbf{Output} \\
\midrule

GPT-5.6-luna
& Base model for prompting, memory and ToM baselines. Reasoning effort, interaction length and all three naturalistic settings
& 0.60 & 3.60 \\
\addlinespace[5pt]

GPT-6.1-sol
& Reasoning effort and structured notes on \benchname{}. Direct answering on \emph{Friends} and in multi-agent gameplay
& 6.00 & 30.00 \\
\addlinespace[5pt]

DeepSeek-V4.1-Flash
& FANToM, \emph{Friends} and multi-agent gameplay
& 1.00 & 4.00 \\
\addlinespace[5pt]

Qwen3.5-27B
& Accuracy by belief order and number of perspectives required (Supplementary Fig.~\ref{sf2}e)
& 0.60 & 4.80 \\
\addlinespace[5pt]

Qwen3-235B-A22B-Instruct-2507
& \emph{Friends} and multi-agent gameplay
& 2.50 & 10.00 \\

\midrule
\textbf{Additional API models}
& \multicolumn{3}{l@{}}{\textbf{Evaluation}} \\
\midrule

gpt-oss-120B, Kimi K3,\newline Gemini 3.8 Flash, GPT-6.2-sol
& \STwide{Direct answering and \methodname{} on \benchname{} conversations of approximately 500 messages (Fig.~\ref{fig2}d)} \\
\addlinespace[5pt]

GPT-4o-mini, Qwen3-4B,\newline Gemini-2.5-Flash-Lite
& \STwide{Direct answering on the questions used in the human experiments (Fig.~\ref{fig5}c). Length stress test at temperature 0 on five conversations of approximately 4,000 messages (Supplementary Fig.~\ref{sf3}d)} \\

\midrule
\textbf{Local models}
& \multicolumn{3}{l@{}}{\textbf{Mechanistic analyses}} \\
\midrule

Qwen2.5-7B, Qwen2.5-14B
& \STwide{Direct answering with both models and token-level interventions in Qwen2.5-14B (Fig.~\ref{fig4}b,c and Supplementary Fig.~\ref{sf5}a)} \\
\addlinespace[5pt]

Llama-3.1-8B, Llama-3.1-70B
& \STwide{Direct answering with 4-bit NormalFloat (NF4) quantisation in selected runs. Attention blocking in Llama-3.1-8B (Fig.~\ref{fig4}c)} \\
\addlinespace[5pt]

Qwen3-14B
& \STwide{Direct answering and interventions in written reasoning traces (Supplementary Figs.~\ref{sf5}a and~\ref{sf6})} \\
\addlinespace[5pt]

Gemma 4 31B, Gemma 4 26B-A4B
& \STwide{Attention blocking and activation patching (Fig.~\ref{fig4}c and Supplementary Fig.~\ref{sf4}f)} \\

\bottomrule
\end{tabular}

\par\medskip
\parbox{\textwidth}{\raggedright\fontsize{8}{9.5}\selectfont
Local models use \texttt{bfloat16} precision unless otherwise indicated. For these analyses, we use sampling only for written reasoning in Qwen3-14B.}
\end{table}

\clearpage

\begin{table}[!p]
\caption{\textbf{Belief accuracy and resource use on \benchname{}.}
For conversations of approximately 500 messages, we report mean API cost, number of calls and call time per question. Shared processing is counted once per conversation. Call time includes the full duration of each parallel call. Costs use the rates in Supplementary Table~\ref{tab:models}. Dashes indicate unreported values.}
\label{tab:cost}
\centering
\STbody{8}{9.1}{3pt}

\begin{tabular*}{\textwidth}{@{\extracolsep{\fill}}lrrrr@{}}
\toprule
\textbf{Method or model}
& \textbf{Accuracy (\%)}
& \textbf{Cost (USD)}
& \textbf{Calls}
& \textbf{Call time (s)} \\
\midrule

\STgroup{5}{Methods evaluated with GPT-5.6-luna} \\[1pt]

Direct answering         & 69.4 & 0.0046 & 1.0 & 14.2 \\
Medium-effort reasoning  & 73.6 & 0.0074 & --- & --- \\
Chain-of-thought prompting & 68.8 & 0.0046 & 1.0 & 14.0 \\
Few-shot prompting       & 71.2 & 0.0061 & 1.0 & 14.8 \\[2pt]

Truncation (last 20 messages) & 35.9 & 0.0007 & 1.0 & 7.7 \\
RAG                      & 50.1 & 0.0006 & 1.0 & 13.4 \\
GraphRAG                 & 60.0 & 0.0045 & 1.4 & 23.4 \\
Running summary          & 62.9 & 0.0017 & 1.4 & 18.4 \\[2pt]

SymbolicToM               & 78.4 & 0.0017 & 1.0 & 7.2 \\
SimToM                    & 79.8 & 0.0093 & 2.0 & 40.3 \\
RecToM                    & 81.7 & 0.0133 & 3.2 & 60.8 \\
\methodname{}             & 98.6 & 0.0019 & 0.9 & 8.0 \\

\midrule
\STgroup{5}{Direct answering with other models} \\[1pt]

GPT-6.1-sol                  & 76.8 & 0.0474 & --- & --- \\
DeepSeek-V4.1-Flash          & 52.6 & 0.0067 & --- & --- \\
Qwen3.5-27B                  & 51.8 & 0.0048 & --- & --- \\
Qwen3-235B-A22B-Instruct-2507 & 52.0 & 0.0193 & --- & --- \\

\bottomrule
\end{tabular*}
\end{table}


\begin{table}[!p]
\caption{\textbf{Direct answering by request format.}
GPT-5.6-luna receives the history up to each question or all 60 time-stamped questions with the full conversation. Reasoning effort is set to \texttt{none}. Accuracy (\%) and 95\% confidence intervals (CIs) are based on 50 conversations of approximately 500 messages.}
\label{tab:onecall}
\centering
\STbody{8}{9.1}{3pt}

\begin{tabular*}{\textwidth}{@{\extracolsep{\fill}}lrrrrr@{}}
\toprule
\multicolumn{2}{@{}c}{\textbf{Belief questions}}
& \multicolumn{2}{c}{\textbf{One call per question}}
& \multicolumn{2}{c@{}}{\textbf{One call per conversation}} \\
\cmidrule(r){1-2}\cmidrule(lr){3-4}\cmidrule(l){5-6}

Reviewed order & $n$ & Accuracy & 95\% CI & Accuracy & 95\% CI \\
\midrule

1 & 850 & 94.4 & 92.4--96.2 & 80.7 & 75.9--85.1 \\
2 & 521 & 76.0 & 72.1--79.8 & 58.2 & 52.4--64.2 \\
3 & 374 & 40.6 & 36.1--45.0 & 45.7 & 39.9--51.2 \\
4 & 255 & 26.7 & 21.5--32.5 & 40.8 & 32.8--48.2 \\
5 & 50  & 10.0 & 2.0--18.0  & 8.0  & 2.0--16.0 \\[2pt]

All & 2,050 & 69.4 & 67.7--71.1 & 61.9 & 58.6--65.0 \\

\bottomrule
\end{tabular*}
\end{table}


\begin{table}[!p]
\caption{\textbf{Independent compilations of the reading rules.}
We compile the nine rules without access to the reference executor. On identical event records from 50 conversations of approximately 100 messages, each program misses the same three of 2,050 belief questions. Results are per compilation.}
\label{tab:compile}
\centering
\STbody{8}{9.3}{2.5pt}

\begin{tabular*}{\textwidth}{@{\extracolsep{\fill}}llllrr@{}}
\toprule
\textbf{Program}
& \textbf{Code}
& \textbf{Tests}
& \textbf{Adjudication}
& \textbf{Accuracy (\%)}
& \textbf{Errors} \\
\midrule

\texttt{base7} (main)
& GPT-5.4 & GPT-4.1 & o3 & 99.85 & 3 \\

Compilations 1--3
& \multicolumn{3}{c}{GPT-5.6-luna in all three roles}
& 99.85 & 3 \\

\bottomrule
\end{tabular*}
\end{table}

\clearpage


\begin{table}[!p]
\caption{\textbf{Design of the human experiments.}
Adults recruited separately through Credamo completed the tasks in Chinese. Counts show participants included out of submissions received. Submission totals were unavailable for the two platform cohorts. Where a single coder classified notes, scores were visible. Language models coded notes without scores. The 9- and 10-item tests comprised higher-order questions only.}
\label{tab:humandesign}
\centering
\STbody{8}{9.1}{3pt}

\begin{tabular}{@{}>{\raggedright\arraybackslash}p{65pt}%
                    >{\centering\arraybackslash}p{42pt}%
                    >{\centering\arraybackslash}p{25pt}%
                    >{\raggedright\arraybackslash}p{\dimexpr\textwidth-220pt\relax}%
                    >{\raggedright\arraybackslash}p{64pt}@{}}
\toprule
\textbf{Condition}
& \textbf{Included}
& \textbf{Items}
& \textbf{Instructions}
& \textbf{Note coding} \\
\midrule

\STgroup{5}{October 2026, one 100-message conversation} \\
\addlinespace[1pt]

No notes
& 29 of 31
& 18
& Read without taking notes
& --- \\
\addlinespace[2pt]

Free notes
& 28 of 30
& 18
& Take notes freely on paper
& One coder \\
\addlinespace[2pt]

Template
& 24 of 30
& 18
& Record and filter updates after one demonstration
& One coder \\

\midrule
\STgroup{5}{December 2026, the same 100-message conversation} \\
\addlinespace[2pt]

Free notes
& 98 of 100
& 18
& Take notes freely on paper
& Two models and an adjudicator \\
\addlinespace[2pt]

Template with practice
& 24 of 26
& 18
& Practise recording and filtering with feedback
& One coder \\
\addlinespace[2pt]

Completed table
& 21 of 28
& 9
& Filter the table on each page after two practice rounds
& One coder \\

\midrule
\STgroup{5}{December 2026, two conversations per participant on the reading platform} \\
\addlinespace[2pt]

Paper template
& 25
& 10
& Use the on-screen template
& Two models \\
\addlinespace[2pt]

Interactive table
& 25
& 10
& Use the on-screen table from the second block onwards
& Interaction logs \\

\bottomrule
\end{tabular}
\end{table}


\begin{table}[!p]
\caption{\textbf{Correct responses to individual belief questions.}
Cells give the number of participants who answered correctly. Items follow Supplementary Fig.~\ref{sf8}b. Chains show the order of attribution. We group December free-note participants by whether they constructed a message table. Dashes mark questions not administered.}
\label{tab:humanitems}
\centering
\STbody{8}{9}{1.7pt}

\begin{tabular*}{\textwidth}{@{\extracolsep{\fill}}cclcccccc@{}}
\toprule
\multicolumn{3}{@{}c}{\textbf{Belief question}}
& \multicolumn{3}{c}{\textbf{October 2026}}
& \multicolumn{3}{c@{}}{\textbf{December 2026}} \\
\cmidrule(r){1-3}\cmidrule(lr){4-6}\cmidrule(l){7-9}

 & & & No & Free & & No & Own & Table \\
Order & Item & Chain & notes & notes & Template & table & table & given \\
 & & & $n=29$ & $n=28$ & $n=24$ & $n=85$ & $n=13$ & $n=21$ \\
\midrule

\multirow{3}{*}{1}
& 1 & A & 17 & 17 & 20 & 55 & 10 & --- \\
& 2 & A & 26 & 24 & 23 & 83 & 13 & --- \\
& 3 & D & 29 & 22 & 23 & 79 & 13 & --- \\

\addlinespace[2pt]

\multirow{3}{*}{2}
& 4 & B$\rightarrow$D & 22 & 25 & 19 & 58 & 12 & --- \\
& 5 & A$\rightarrow$E & 25 & 26 & 21 & 70 & 12 & --- \\
& 6 & B$\rightarrow$D & 24 & 21 & 19 & 69 & 12 & --- \\

\addlinespace[2pt]

\multirow{3}{*}{3}
& 7 & A$\rightarrow$B$\rightarrow$D & 3 & 1 & 4 & 4 & 4 & 8 \\
& 8 & B$\rightarrow$A$\rightarrow$D & 5 & 4 & 1 & 21 & 5 & 13 \\
& 9 & A$\rightarrow$E$\rightarrow$C & 13 & 11 & 16 & 41 & 13 & 17 \\

\addlinespace[2pt]

\multirow{3}{*}{4}
& 10 & A$\rightarrow$C$\rightarrow$B$\rightarrow$D & 3 & 1 & 4 & 3 & 3 & 2 \\
& 11 & E$\rightarrow$C$\rightarrow$B$\rightarrow$D & 10 & 9 & 8 & 21 & 4 & 11 \\
& 12 & A$\rightarrow$E$\rightarrow$C$\rightarrow$B & 7 & 14 & 10 & 45 & 8 & 13 \\

\addlinespace[2pt]

\multirow{3}{*}{5}
& 13 & A$\rightarrow$E$\rightarrow$C$\rightarrow$B$\rightarrow$D & 1 & 1 & 4 & 5 & 4 & 6 \\
& 14 & E$\rightarrow$A$\rightarrow$C$\rightarrow$B$\rightarrow$D & 0 & 0 & 3 & 6 & 2 & 8 \\
& 15 & B$\rightarrow$A$\rightarrow$E$\rightarrow$C$\rightarrow$D & 1 & 2 & 1 & 15 & 2 & 13 \\

\bottomrule
\end{tabular*}
\end{table}

\clearpage
\endgroup



\begin{figure}[p]\centering
\includegraphics[width=\textwidth,height=0.85\textheight,keepaspectratio]{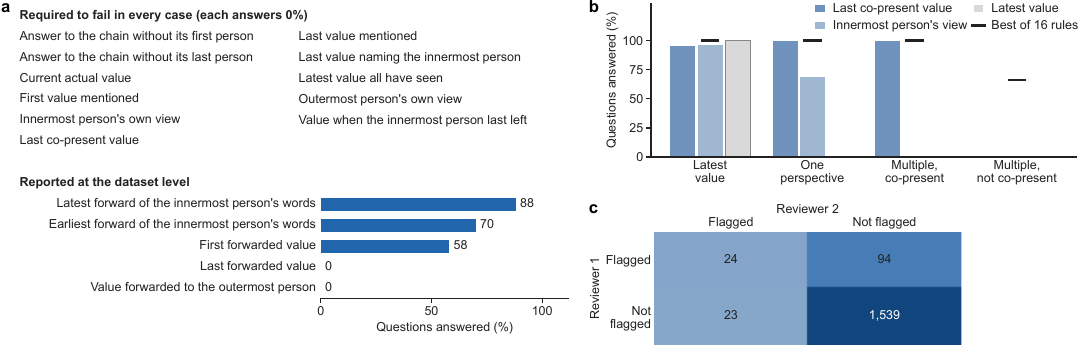}
\caption{\textbf{Benchmark validation and shortcut controls.}
\textbf{a}, Accuracy of 16 deterministic shortcut rules on the 50 main fifth-order questions in \benchname{}. The generator requires the first 11 rules to fail on each main question. The remaining five rules, based on forwarded messages, are evaluated across the benchmark without imposing this constraint.
\textbf{b}, Accuracy of three representative shortcuts and the best-performing rule among all 16 within each question class. Questions are grouped according to whether the latest value supplies the answer ($n=1{,}068$), one perspective suffices ($n=160$) or multiple perspectives are required. The latter group is divided by whether the most recent value jointly witnessed by all named participants supplies the answer ($n=517$) or does not ($n=305$).
\textbf{c}, Agreement between two reviewers assessing 1,680 questions from 28 conversations. Cells give counts of questions classified as unnatural or ambiguous (flagged) or otherwise (not flagged). The reviewers flag 7.0\% and 2.8\% of questions, respectively, with 93.0\% overall agreement and Cohen's $\kappa=0.26$.}
\label{sf1}
\end{figure}


\begin{figure}[p]\centering
\includegraphics[width=\textwidth,height=0.85\textheight,keepaspectratio]{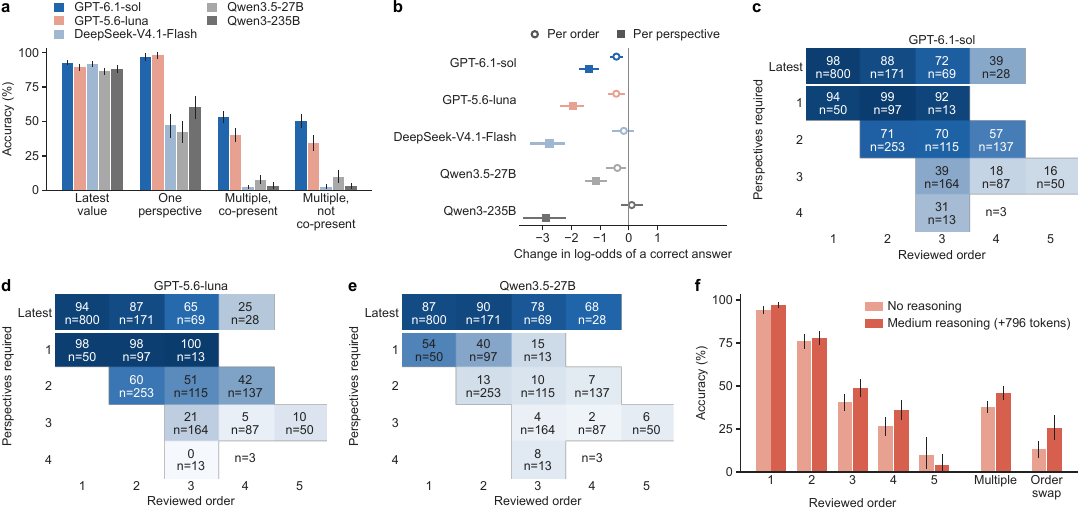}
\caption{\textbf{Belief order, perspective demands and reasoning effort.}
Evaluations use the 50 reviewed conversations from \benchname{} at approximately 500 messages, with reasoning effort set to \texttt{none} unless otherwise indicated.
\textbf{a}, Direct-answering accuracy of five language models by question class (Supplementary Fig.~\ref{sf1}b).
\textbf{b}, Change in the log odds of a correct answer per additional order of attribution or required perspective. Both predictors are estimated jointly using logistic regression on 982 questions whose reference answers differ from the latest value. Intervals show 95\% percentile confidence intervals from 500 bootstrap resamples of conversations.
\textbf{c--e}, Accuracy by reviewed order and number of perspectives required for GPT-6.1-sol (\textbf{c}), GPT-5.6-luna (\textbf{d}) and Qwen3.5-27B (\textbf{e}). A perspective can leave the current answer unchanged while restricting the evidence available at subsequent levels, allowing the number of required perspectives to exceed the reviewed order (Methods). Cells show accuracy (\%) and question counts on a common colour scale. Only counts are shown for cells with fewer than ten questions.
\textbf{f}, GPT-5.6-luna accuracy with reasoning effort set to \texttt{none} or \texttt{medium}, by reviewed order and on questions requiring multiple perspectives or a change in the order of attribution.
Error bars in \textbf{a} and \textbf{f} show 95\% confidence intervals across conversations.}
\label{sf2}
\end{figure}


\begin{figure}[p]\centering
\includegraphics[width=\textwidth,height=0.85\textheight,keepaspectratio]{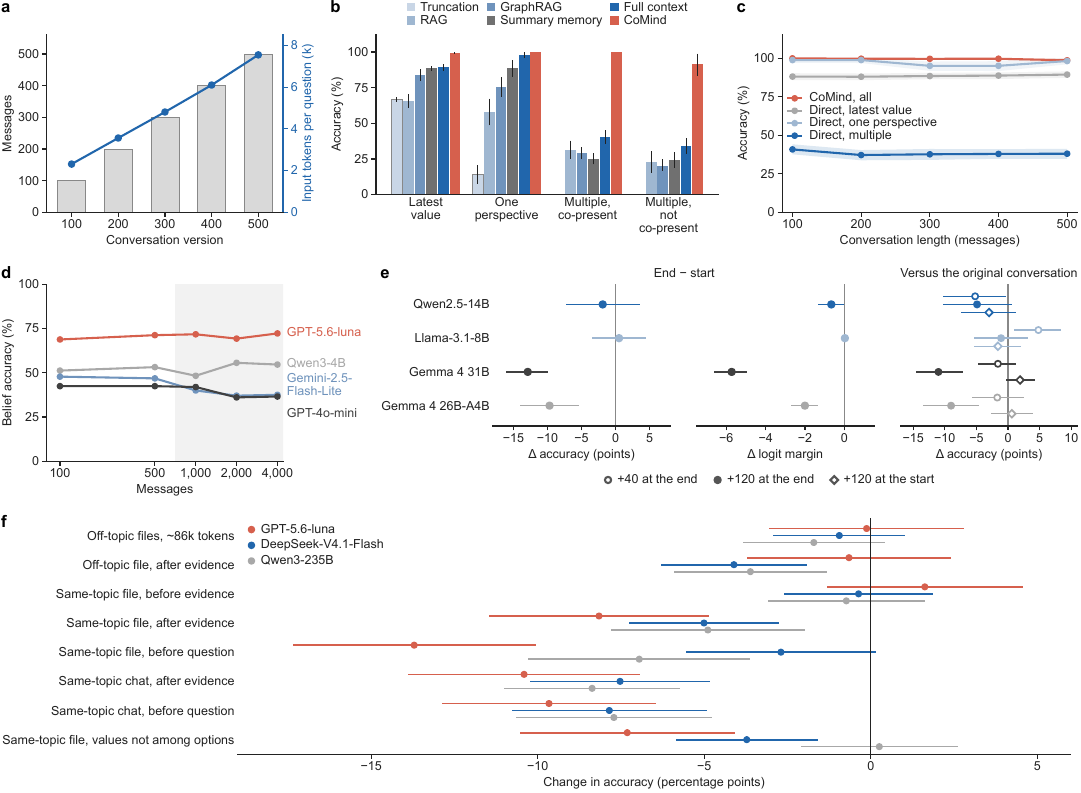}
\caption{\textbf{Interaction length, memory and interference in belief tracking.}
\textbf{a}, Conversation length and mean input tokens per question for direct answering across five versions of each conversation. Belief-relevant events, their audiences and reference answers remain fixed.
\textbf{b}, Accuracy of four streaming memory methods, full-context answering and \methodname{} by question class at approximately 500 messages.
\textbf{c}, Overall accuracy with \methodname{} and direct-answering accuracy by question class across conversation lengths. Panels \textbf{a--c} use GPT-5.6-luna.
\textbf{d}, Direct-answering accuracy of four language models on 205 belief questions from five conversations extended to approximately 4,000 messages (shaded region).
\textbf{e}, Changes in accuracy and logit margin when 120 unrelated messages are added at the end versus the start of a conversation. Comparisons with the original conversation also include 40 messages added at the end. Each model answers 630 single-perspective questions from the original 100-case release of \benchname{}.
\textbf{f}, Paired changes in direct-answering accuracy following the insertion of files or chat messages into 20 conversations (739--820 belief questions per comparison). Same-topic material describes another plan with the same candidate values. We vary its position relative to the determining event and the question, and separately test competing values outside the answer options. Reference answers and determining events remain unchanged.
Error bars and shaded bands show 95\% confidence intervals across conversations (\textbf{b}, \textbf{c}, \textbf{e}) or questions (\textbf{f}).}
\label{sf3}
\end{figure}


\begin{figure}[p]\centering
\includegraphics[width=\textwidth,height=0.85\textheight,keepaspectratio]{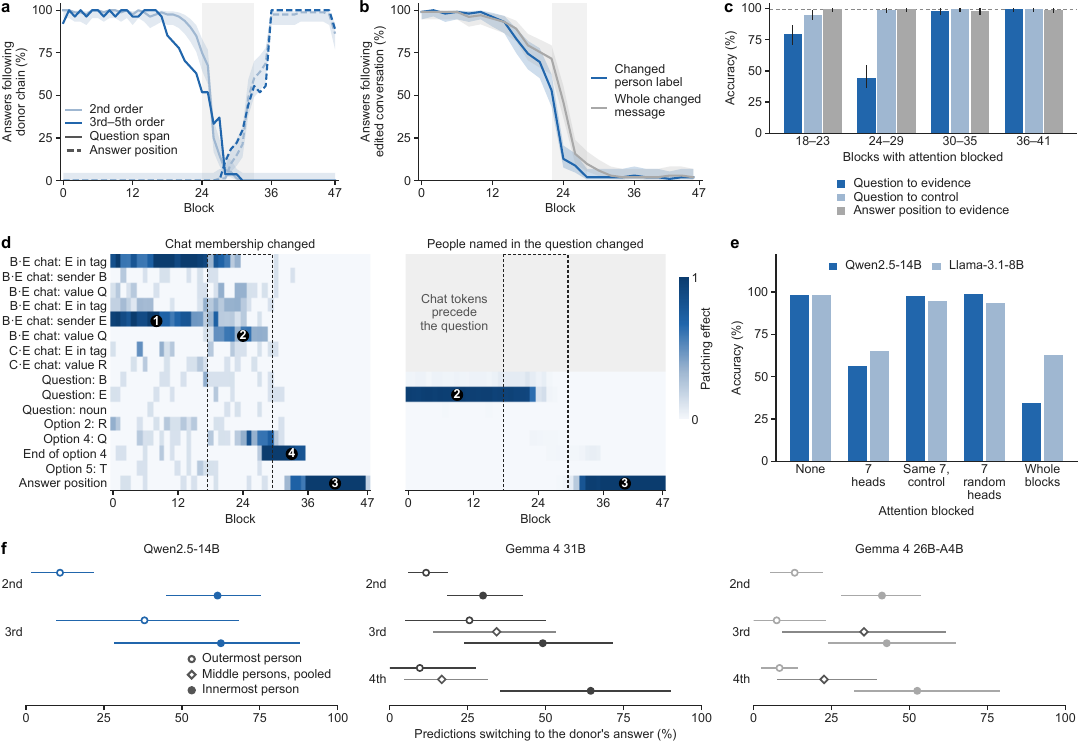}
\caption{\textbf{Causal interventions in person-specific evidence retrieval.}
Analyses use the original 100-case release of \benchname{} at approximately 100 messages.
\textbf{a}, Percentage of predictions matching the donor's answer after activation patching between questions of the same order that specify different perspective chains in the same conversation. Patching targets the question span (solid lines) or answer position (dashed lines) in Qwen2.5-14B, using 80 second-order and 27 third- to fifth-order pairs.
\textbf{b}, Percentage of predictions following an edited conversation after patching the changed participant label or the entire edited message (102 pairs). Shaded windows in \textbf{a} and \textbf{b} mark blocks 24--33 and 22--28, respectively.
\textbf{c}, Second-order accuracy after blocking attention from the question to evidence or control messages, or from the answer position to evidence messages, in successive windows of transformer blocks. The dashed line marks accuracy without intervention.
\textbf{d}, Single-token activation patching after changing chat membership (left) or the participants named in a question (right). Numbered markers identify representations of chat membership, evidence retrieval, transfer to the answer position and mapping to the answer option.
\textbf{e}, Accuracy on 150 held-out questions after jointly blocking attention to evidence messages in seven selected heads. Controls target matched messages, randomly selected heads or all heads in the corresponding blocks.
\textbf{f}, Percentage of predictions switching to the donor's answer after patching individual participant labels between questions that name the same people in different orders. Results are grouped by position in the perspective chain and shown where at least five pairs are available for both outermost and innermost positions.
Error bars and shaded bands show 95\% confidence intervals.}
\label{sf4}
\end{figure}


\begin{figure}[p]\centering
\includegraphics[width=\textwidth,height=0.85\textheight,keepaspectratio]{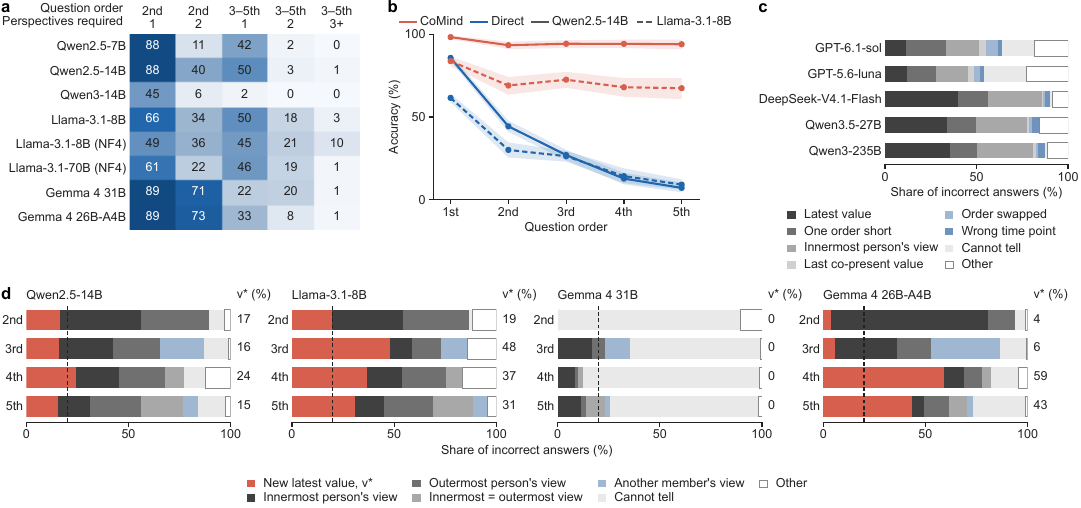}
\caption{\textbf{Perspective demands and sources of belief attribution errors.}
\textbf{a}, Direct-answering accuracy (\%) of eight open-weight model variants by belief order and number of perspectives required, on questions whose reference answers differ from the latest value. Question counts are provided in the source data.
\textbf{b}, Accuracy by belief order with and without \methodname{} for Qwen2.5-14B (solid lines) and Llama-3.1-8B (dashed lines). Shaded bands show 95\% confidence intervals across conversations. Panels \textbf{a} and \textbf{b} use the original 100-case release of \benchname{} at approximately 100 messages.
\textbf{c}, Distribution of incorrect direct answers across distractor types for five language models on the 50 reviewed conversations at approximately 500 messages (475--988 errors per model). Responses matching multiple distractor types contribute equally to each.
\textbf{d}, Distribution of errors in matched conversations introducing a new latest value, $v^*$, while preserving the reference answer. At second and third order, two participants outside the queried chain introduce $v^*$, so no one in the chain holds that belief. At fourth and fifth order, two participants within the chain introduce $v^*$, which also matches their beliefs. Dashed lines mark the expected share of errors under uniform selection among the five incorrect options.}
\label{sf5}
\end{figure}


\begin{figure}[p]\centering
\includegraphics[width=\textwidth,height=0.85\textheight,keepaspectratio]{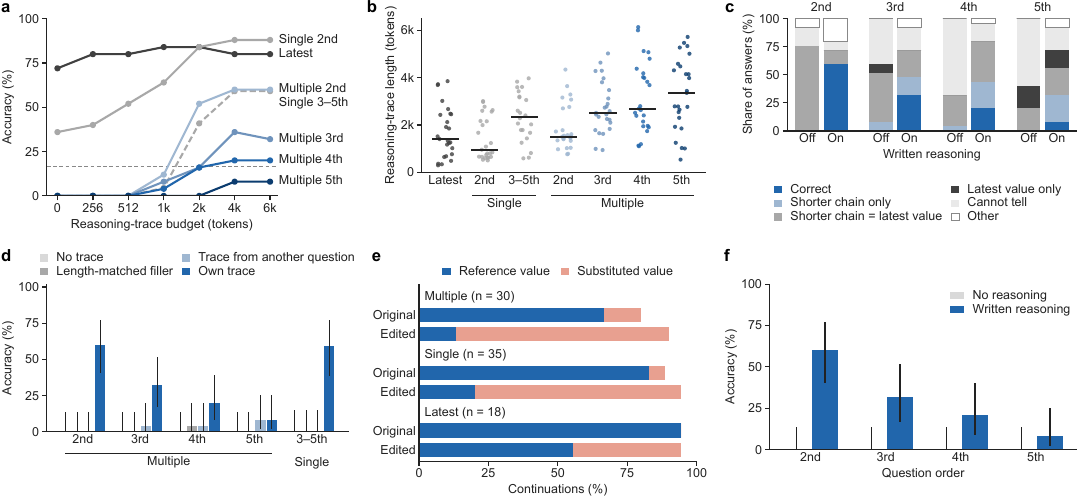}
\caption{\textbf{The contribution of written intermediate judgements to higher-order reasoning.}
Analyses use Qwen3-14B on the original 100-case release of \benchname{} at approximately 100 messages, with 25 questions per class unless otherwise indicated.
\textbf{a}, Accuracy after truncating reasoning traces at different token budgets. Questions are grouped by whether the latest value supplies the answer, one perspective suffices (single) or multiple perspectives must be combined (multiple). Tick labels give the question order. The dashed line marks chance.
\textbf{b}, Length of untruncated reasoning traces by question class. Horizontal bars indicate medians.
\textbf{c}, Distribution of correct answers and error types with and without written reasoning on questions requiring multiple perspectives. Responses matching both a shorter perspective chain and the latest value are shown separately.
\textbf{d}, Accuracy with the original reasoning trace, length-matched filler, a length-matched trace from another question or no trace.
\textbf{e}, Percentage of continuations matching the reference or substituted value after retaining the original trace (original) or editing an intermediate belief value (edited). The analysis includes 30 multiple-perspective, 35 single-perspective and 18 latest-value questions.
\textbf{f}, Accuracy with and without written reasoning by belief order on questions requiring multiple perspectives. Error bars show 95\% Wilson confidence intervals.
}
\label{sf6}
\end{figure}


\begin{figure}[p]\centering
\includegraphics[width=\textwidth,height=0.85\textheight,keepaspectratio]{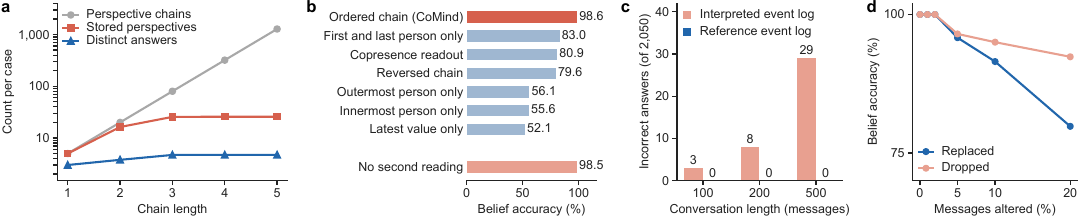}
\caption{\textbf{State sharing, ordered perspective composition and robustness of \methodname{}.}
Evaluations use GPT-5.6-luna on the 50 reviewed conversations from \benchname{}.
\textbf{a}, Numbers of perspective chains, distinct event histories and distinct answers per conversation by chain length, shown on a logarithmic scale. Chains with identical event histories share a stored perspective.
\textbf{b}, Belief accuracy on 2,050 questions at approximately 500 messages using the specified perspective order or six alternative readouts of the same interpreted event record. The copresence readout applies the innermost participant's update rule to events accessible to everyone in the chain, including messages received through separate forwards. The condition without a second reading varies event interpretation while retaining the ordered readout.
\textbf{c}, Number of incorrect answers out of 2,050 belief questions at each conversation length using the interpreted or reference event record. Across 1,192 value-bearing messages per length, interpretation accuracy is 99.92\%, 99.83\% and 99.66\% at approximately 100, 200 and 500 messages, respectively.
\textbf{d}, Belief accuracy after randomly replacing or removing a proportion of values in the reference event record at approximately 500 messages. Each point averages five random selections of messages.}
\label{sf7}
\end{figure}

\begin{figure}[p]\centering
\includegraphics[width=\textwidth,height=0.85\textheight,keepaspectratio]{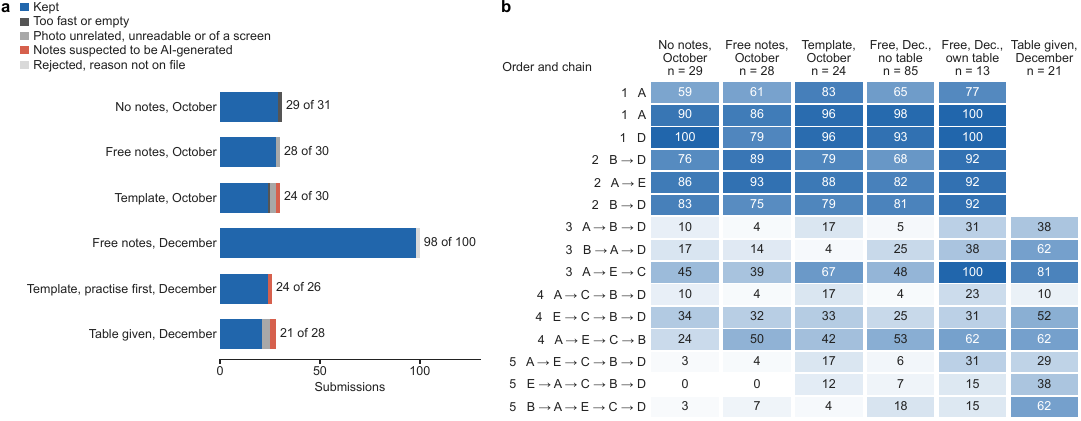}
\caption{\textbf{Participant inclusion and accuracy on individual belief questions.}
All cohorts shown read the same 100-message conversation from \benchname{} in Chinese.
\textbf{a}, Submissions included and excluded across six recruitment cohorts, with exclusions grouped by reason. Numbers indicate participants included out of submissions received. Submission totals were unavailable for the two additional platform cohorts (Supplementary Table~\ref{tab:humandesign}).
\textbf{b}, Percentage of participants answering each of 15 belief questions correctly. Rows indicate belief order and the corresponding perspective chain, with letters denoting the five participants in the conversation. The December free-note cohort is divided according to whether participants spontaneously construct a message table. Participants given the completed table answer only the nine third- to fifth-order questions. Each question has six options, giving a chance accuracy of approximately 17\%. Response counts are provided in Supplementary Table~\ref{tab:humanitems}.}
\label{sf8}
\end{figure}

\begin{figure}[p]\centering
\includegraphics[width=\textwidth,height=0.85\textheight,keepaspectratio]{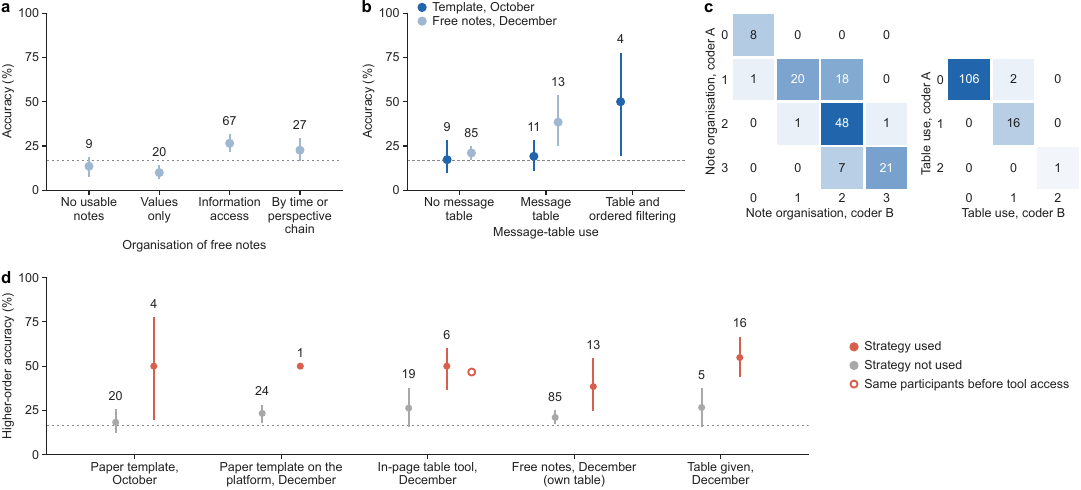}
\caption{\textbf{Note-taking strategies and higher-order belief accuracy.}
\textbf{a}, Higher-order accuracy by how participants organise their free notes, pooling the October and December cohorts ($n=123$ of 126 participants with coded notes).
\textbf{b}, Accuracy by message-table construction and ordered perspective filtering. The October template cohort receives instruction in both operations, whereas the December free-note cohort receives no guidance on note-taking. Some participants in the latter cohort spontaneously construct a message table, although none cross out rows.
\textbf{c}, Agreement between two language-model coders blind to participants' scores and experimental conditions ($n=125$ sets of notes: 98 from the December free-note cohort and 27 from the platform template cohort). Cells show counts. Cohen's $\kappa$ is 0.67 for note organisation and 0.94 for table use. A third coder resolves disagreements.
\textbf{d}, Higher-order accuracy by observed strategy use across five cohorts, assessed from note photographs or interaction logs for the interactive table. The open circle shows accuracy for the same six tool users before the tool is introduced. Comparisons are descriptive, with questions and classification criteria varying across cohorts (Supplementary Note~2).
In \textbf{a}, \textbf{b} and \textbf{d}, dots indicate group means, error bars show 95\% bootstrap confidence intervals across participants and numbers give group sizes. Dotted lines mark chance.}
\label{sf9}
\end{figure}

\end{document}